%% file: paper.tex
\PassOptionsToPackage{headheight=48pt}{geometry}
\documentclass{TEAI}
\usepackage{tabularx,enumitem,listings,titletoc}
\usepackage{helvet}
\usepackage{hyperref}
\newcolumntype{Y}{>{\raggedright\arraybackslash}X}
\definecolor{geolight}{HTML}{F0F5F8}
\newcommand{\ourrow}{\rowcolor{geolight}}
\newcommand{\Rabs}{R_{\mathrm{abs}}}
\newcommand{\Dgeo}{D_{\mathrm{geo}}}
\newcommand{\PPC}{\mathrm{PPC}}
\setlist[itemize]{leftmargin=*,topsep=3pt,itemsep=1pt,parsep=0pt}
\hypersetup{bookmarksdepth=2,linktoc=all}
\newtcolorbox{promptbox}[1]{
    enhanced, breakable, title={#1}, fonttitle=\bfseries,
    coltitle=black, colbacktitle=black!9, colback=black!2,
    colframe=black!40, boxrule=.45pt, sharp corners,
    boxsep=0pt, left=7pt, right=7pt, top=5pt, bottom=5pt,
    before skip=6pt, after=\par\nobreak,
    fontupper={\fontsize{9}{10.5}\selectfont},
    before upper={\setlength{\parindent}{0pt}\setlength{\parskip}{2pt}}
}

\title{GeoReact: Learning and Evaluating Geometry-Conditioned Physical Video Continuation}

\renewcommand{\authorfont}{\fontsize{13}{15.5}\selectfont}
\renewcommand{\affiliationfont}{\fontsize{12}{15.5}\selectfont}
\makeatletter
\renewcommand\addtolist[5][]{%
  \begingroup
    \if\relax#3\relax
      \def\sep{}%
    \else
      \def\sep{#5}%
    \fi
    \let\protect\@unexpandable@protect
    \xdef#3{\expandafter{#3}\sep #4[#1]{#2}}%
  \endgroup
}
\makeatother
\renewcommand\author[2][]{\addtolist[#1]{#2}{\authorlist}{\authorformat}{\quad}}
\author{Ya Gao}
\author{Conghan Yue}
\author{Yifei Song}
\author{Jiaxin Li}
\author[\dagger]{Zhineng Chen}

\affiliation{Institute of Trustworthy Embodied AI, Fudan University}

\renewcommand{\checkdatafont}{\fontsize{9.5}{13}\selectfont}
\renewcommand\checkdataformat[2][]{{\checkdatafont {\bfseries #1:} #2}}

\checkdata[Contact]{\href{mailto:ygao24@m.fudan.edu.cn}{ygao24@m.fudan.edu.cn}}
\checkdata[Project Page]{\url{https://gao7677.github.io/GeoReact/}}

\abstract{Physical video continuation requires predicting how observed motion evolves under the constraints imposed by scene geometry. Recent studies have examined how geometric variations affect generated events and trajectories, but mainly in image-to-video (I2V) settings conditioned on a single initial frame, which depicts scene geometry without providing a temporal record of incoming object motion. Consequently, how models continue observed motion under different geometric conditions remains underexplored.
We present \textbf{GeoReact}, a framework for learning and evaluating geometry-conditioned physical video continuation. We construct \textbf{GeoReact-Train}, a simulation dataset of approximately 6.3K videos organized into 1.5K groups of controlled geometric variations. We further establish \textbf{GeoReact-Bench}, comprising 123 videos and 95 registered pairs across 28 groups and 11 rigid-body interaction mechanisms, to evaluate trajectory accuracy, motion responses to geometric changes, motion preservation, and paired physical compatibility. To improve geometry awareness in future prediction, we introduce \textbf{Geometry-Read}, a training-time spatial attention objective that guides future-object queries toward geometry-changed context regions.
Experiments across four video backbones show that GeoReact lowers trajectory error, reduces paired response error by 16.7\%--54.2\%, and increases the paired physical compatibility pass rate by 2.1--26.3 percentage points relative to their respective baselines. Evaluating Cosmos-Nano with GeoReact on CRONOS and Physics-IQ Verified further demonstrates gains beyond our benchmark.}

\hypersetup{pdftitle={GeoReact: Learning and Evaluating Geometry-Conditioned Physical Video Continuation},pdfauthor={Ya Gao, Conghan Yue, Yifei Song, Jiaxin Li, Zhineng Chen}}

\begin{document}
\maketitle

\begingroup

  \renewcommand{\thefootnote}{\fnsymbol{footnote}}
  \footnotetext[2]{Corresponding author.}
\endgroup

\section{Introduction}
\label{sec:intro}

\begin{figure}[!t]
    \centering
    \includegraphics[width=\linewidth]{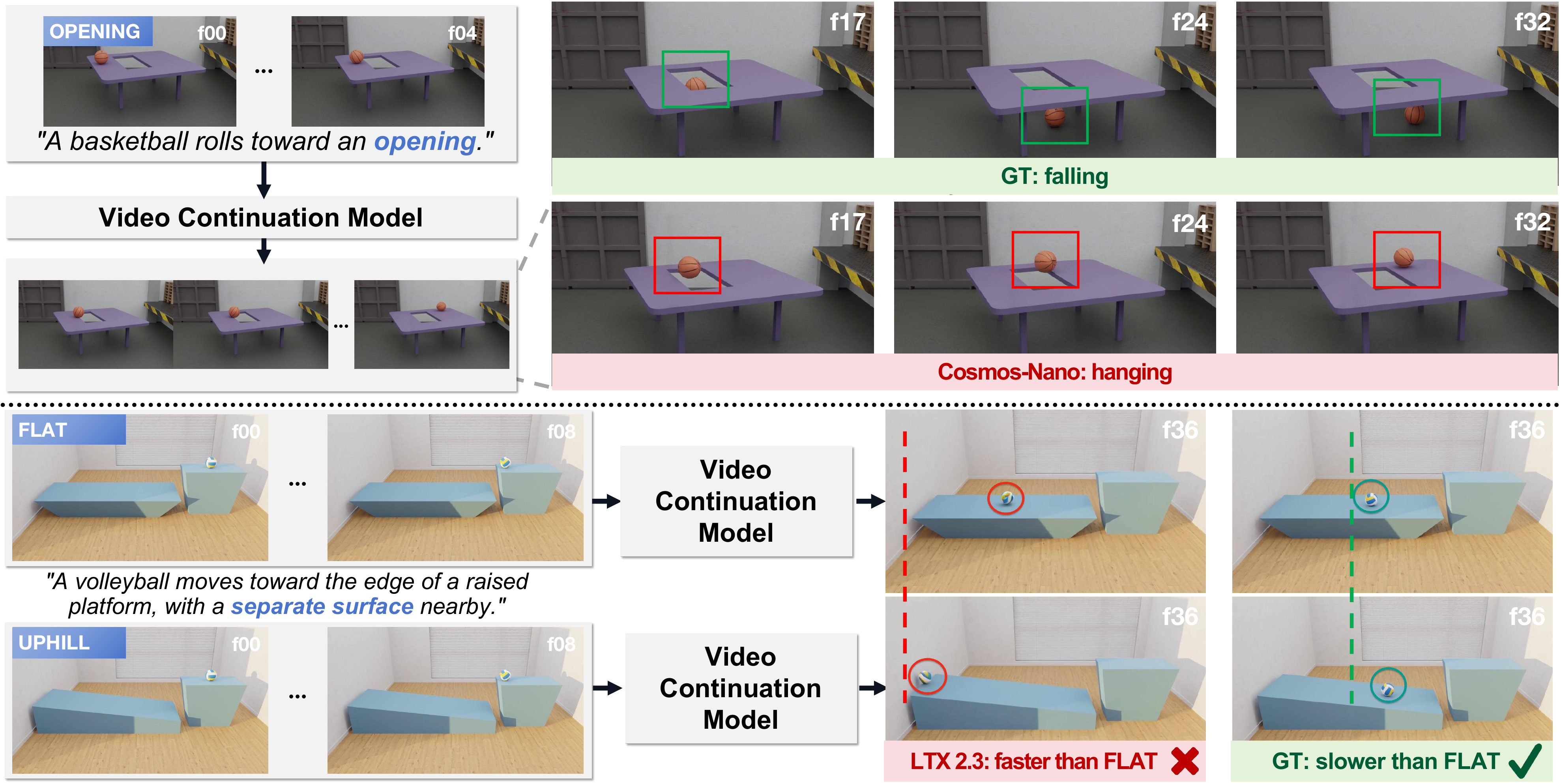}
    \caption{\textbf{Geometry-conditioned prediction failures.}
\textbf{(a) Top:} Cosmos-Nano keeps a basketball above a tabletop opening
through which it should fall.
    \textbf{(b) Bottom:} The displayed prefixes show same incoming
    motion in the flat and uphill cases, yet 
    LTX-2.3 predicts the opposite ordering, although both
    predictions reach the receiver.
    GT denotes ground truth obtained from physics simulation.}
    \label{fig:motivation}
\end{figure}

Physical video continuation~\cite{yang2025cogvideox,hacohen2026ltx2,zhang2026physrvg,shen2026phantom,
zhao2026phyworld,nvidia2025worldsimulationvideofoundation} predicts how observed motion evolves
under the geometry of the scene.
A video prefix provides
evidence of an object's incoming motion, while scene structures
such as openings, ramps, and barriers constrain its subsequent
trajectory and interactions. A physically plausible continuation should reflect changes in motion when geometric variations alter physical interactions, while preserving motion when they do not affect the physical interaction.

However, existing video continuation models do not always account for these geometric constraints when predicting future motion. 
For example,
in Fig.~\ref{fig:motivation}(a), the basketball should fall
through the tabletop opening in the reference video, but Cosmos-Nano~\cite{nvidia2026cosmos3} keeps it
above the tabletop. 
Fig.~\ref{fig:motivation}(b) reveals another failure:
the flat and uphill prefixes show the same incoming motion, but
their simulation futures exhibit different leftward
progress, with less progress uphill. LTX-2.3~\cite{hacohen2026ltx2} predicts
the opposite ordering, although both predictions reach
the receiver.

Existing training resources provide supervision for object-level editing and manipulation~\cite{chang2026give,motamed2026void,janny2022filtered}, variations in physical properties and applied forces~\cite{narayanan2026phyco,yue2026scenario}, and physical laws and rigid-body dynamics~\cite{wang2025wisa,li2025pisa,jain2026rigidbench}.However, they do not specifically provide grouped geometric variations for studying how scene geometry affects future motion in video continuation.
Recent studies have investigated how geometric variations, including changes in support extent, object placement, track profiles, and barrier heights, affect physical events and generated trajectories~\cite{li2026geoflip,li2026geometry}. CausalCascade~\cite{li2026causalcascade} further studies causal event generation and responses to physical interventions (Table~\ref{tab:related_bench}).  Despite their relevance, these studies formulate future generation as image-to-video synthesis conditioned on an initial image. Such conditioning provides scene appearance and geometry but lacks an observed temporal record of incoming motion. In contrast, video continuation must predict future motion from an observed prefix, making it necessary to account for both the incoming motion and the geometric constraints acting on it. How motion evolves under geometric variations given an observed motion history therefore remains insufficiently explored.
To study this problem, we introduce \textbf{GeoReact}, a framework for learning and evaluating geometry-conditioned video continuation. We construct \textbf{GeoReact-Train}, a simulation dataset comprising approximately 1.5K groups and 6.3K videos, with each group containing independently simulated geometric variations of a shared baseline scene. This provides future supervision and cross-condition correspondences.

To evaluate whether models correctly predict motion responses to geometric variations given observed motion histories, we introduce \textbf{GeoReact-Bench}, a benchmark comprising 123 videos and 95 registered pairs across 28 groups and 11 rigid-body interaction mechanisms. It evaluates trajectory accuracy, paired motion responses, and paired physical compatibility (PPC).
To further improve how video continuation models use scene geometry, we propose \textbf{Geometry-Read}, a training spatial attention objective that exploits the grouped structure of GeoReact-Train. It uses context differences across geometric conditions to construct spatial supervision and guides attention from future object queries toward context regions associated with geometric changes.

Experiments across four video models show that GeoReact improves individual trajectory accuracy and reduces paired response error by 16.7\%--54.2\%. 
Ablation studies validate the effectiveness of GeoReact-Train, while Geometry-Read provides additional improvements in paired response accuracy. 
Evaluations on CRONOS~\cite{begiristain2026cronos} and Physics-IQ Verified~\cite{radsch2026physicsiqverified} show that the improvements extend beyond GeoReact-Bench.
Our contributions are:
\begin{itemize}
    \item We establish a framework for geometry-conditioned
    physical video continuation, comprising
    GeoReact-Train (1.5K groups and 6.3K videos) for
    learning from grouped geometric variations, and
    GeoReact-Bench (123 videos, 28 groups, and
    95 registered pairs) for assessing trajectory accuracy,
    motion responses to geometric changes, motion preservation,
    and paired physical compatibility.

    \item Building on the grouped training data, we propose
    \textbf{Geometry-Read}, a spatial attention objective
    applied during training that guides future-object queries
    toward geometry-related context regions.

    \item Experiments on GeoReact-Bench demonstrate improvements
    across four video backbones, while evaluations of
    Cosmos-Nano on two external benchmarks show
    consistent gains.
\end{itemize}

\begin{figure}[!t]
    \centering
    \includegraphics[width=\textwidth]
    {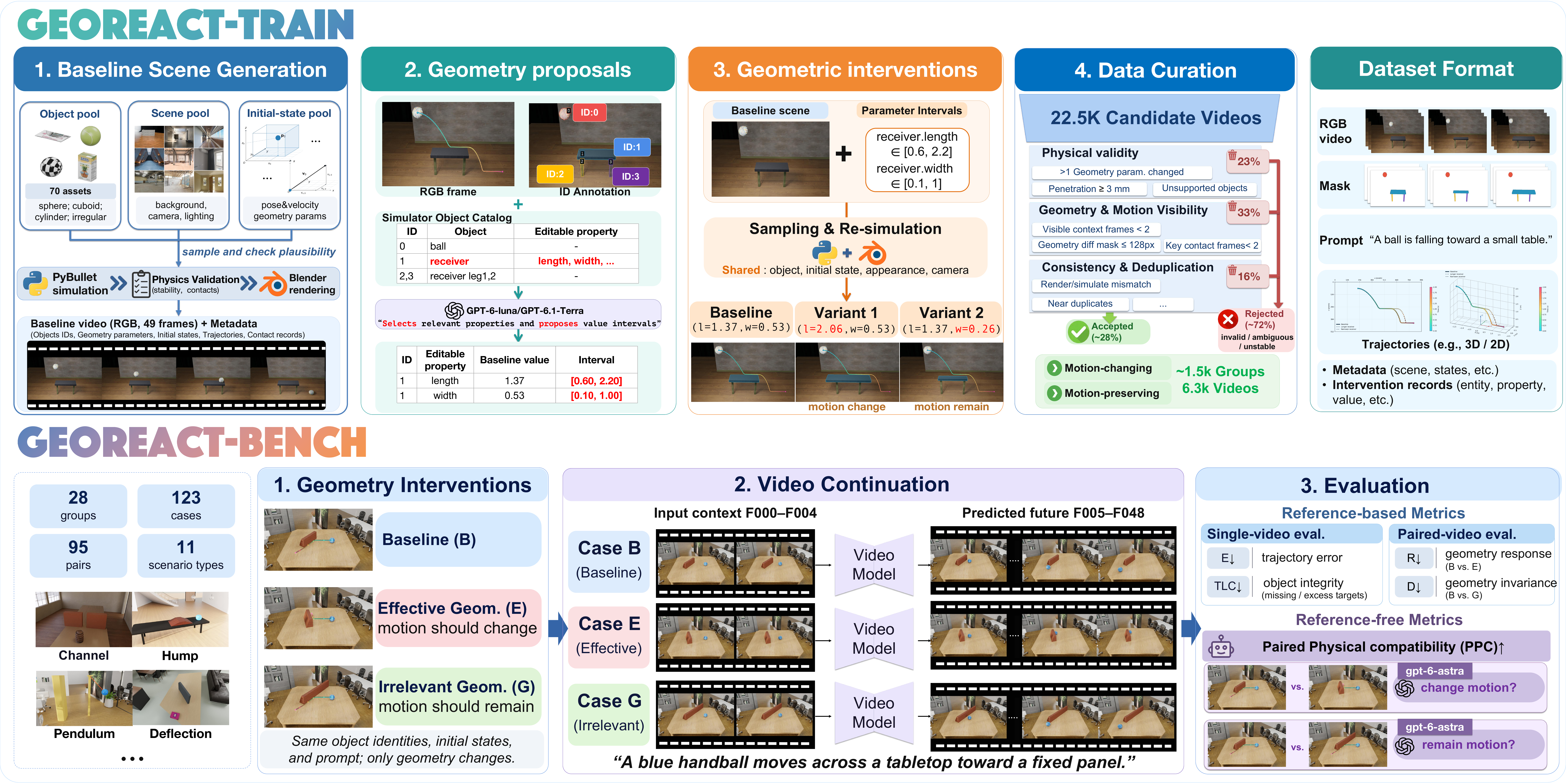}
    \caption{\textbf{GeoReact overview.}
    \textbf{(A) GeoReact-Train:} construction of grouped
    geometric variants with independently simulated futures.
    \textbf{(B) GeoReact-Bench:} per-video and paired evaluation
    of continuations from their respective prefixes.
    B/E/G denote baseline, motion-changing, and motion-preserving
    configurations in the collection.}
    \label{fig:train_bench_overview}
\end{figure}

\section{GeoReact-Train}
\label{sec:train}

\paragraph{Baseline scene generation.}
We construct baseline scenes by sampling from a pool
of 70 object assets, scene settings (background,
camera, and lighting), and initial-state configurations.
The scenes cover 16 rigid-body interaction mechanisms,
such as ramps, obstacle deflection, pendulum motion, and
falls through openings (Appendix~\ref{supp:benchmark}).
Each baseline $B$ is simulated
in PyBullet~\cite{coumans2020pybullet} and validated for physical stability and
contact consistency before being rendered into a
49-frame RGB video using Blender~3.4.0~\cite{blender2022}. We record object
identities, geometry parameters, initial states,
trajectories, and contact information.

\paragraph{Geometry proposals.}
In each proposal round, we randomly select GPT-6 Luna
or GPT-6.1 Terra~\cite{openai2026models}.
The model receives six sampled baseline RGB frames,
object ID annotations, and a simulator catalog of
editable properties.
It proposes up to six executable object-property pairs,
each with one or two nonoverlapping intervals of absolute
values (e.g., receiver length or width, barrier yaw,
ramp angle or length, and channel clear width).
These intervals guide sampling rather than determine
motion outcomes.

\paragraph{Geometric interventions.}
For each baseline scene $B$, a seeded sampler draws
geometric parameter values from the proposed intervals,
enforcing minimum separation from the baseline value
and previously sampled values of the same property.
Each sampled value defines a geometric variant $V_k$
by modifying exactly one geometric parameter of a
stationary scene entity.
All other scene properties, including object identities
and counts, moving object shapes and initial states,
non-intervened physical properties, and gravity, remain
unchanged.
The corresponding collision and rendering geometry
is updated together. Each variant is independently
simulated and rendered to obtain its motion trajectory
and RGB video. Thus, each baseline scene $B$ and its
variants $\{V_k\}_{k=1}^{K}$ form a group.

\paragraph{Data curation.}
We screen 22.5K candidate videos from 2.6K baseline scenes in three stages:
(i) physical validity (e.g., single-parameter edits,
valid initial states, and penetration below 3 mm);
(ii) geometry and motion visibility (e.g., discernible
geometry changes, object visibility, and observable
interactions); and
(iii) consistency (e.g., render--simulation agreement
and near-duplicate removal).
The three stages reject 23\%, 33\%, and 16\% of the
initial candidate pool, respectively, leaving approximately
6.3K videos (6,386 videos, including baseline videos and their geometric
variants) organized into 1.5K groups (1,511 groups) across 16 mechanisms
(Table~\ref{supp:tab:full-train-distribution}).

Each retained video includes RGB frames, object masks,
3D/2D trajectories, scene metadata, and intervention
records. Motion-changing (E) and motion-preserving (G)
labels are determined from simulated trajectories,
rather than VLM proposals.
Each video provides its own future prediction target,
while grouped context differences provide geometry-read
supervision independently of E/G labels.

\begin{table}[!htbp]
\centering
\footnotesize

\caption{\textbf{Comparison of physical video benchmarks and controlled studies.}
We compare task settings, geometric interventions, pair organization,
and cross-condition evaluation.}
\label{tab:related_bench}

\setlength{\tabcolsep}{4pt}
\renewcommand{\arraystretch}{1.12}
\renewcommand{\tabularxcolumn}[1]{m{#1}}

\begin{tabularx}{\textwidth}{@{}
>{\raggedright\arraybackslash}X
c c c c c
@{}}
\toprule
& & & & \multicolumn{2}{c}{Cross-video evaluation}\\
\cmidrule(lr){5-6}
\textbf{Benchmark} / \textbf{study}
& \textbf{Task}
& \shortstack{Parametric\\geometry}
& Pairing
& \shortstack{Motion\\(GT-based)}
& \shortstack{Consistency\\(no future GT)}\\
\midrule
CRONOS~\cite{begiristain2026cronos}
& I2V/V2V$^{*}$ & $\triangle$ & Multi & -- & --\\
Geometry study~\cite{li2026geometry}
& I2V & $\checkmark$ & Multi & $\checkmark$ & $\checkmark$\\
GeoFlip~\cite{li2026geoflip}
& I2V & $\checkmark$ & Pair & -- & --\\
CausalCascade~\cite{li2026causalcascade}
& I2V & $\checkmark$ & Multi & $\checkmark$ & --\\
RigidBench~\cite{jain2026rigidbench}
& I2V & -- & -- & -- & --\\
PCVE-RigidBench~\cite{yue2026videophysedit}
& Edit & -- & Multi & -- & --\\
\ourrow \textbf{GeoReact}
& \textbf{V2V} & $\checkmark$ & \textbf{Multi}
& $\checkmark$ & $\checkmark$\\
\bottomrule
\end{tabularx}

\par\vspace{2pt}
\begin{minipage}{\textwidth}
\scriptsize\raggedright
$\checkmark$: reported; $\triangle$: geometry changes bundled with scene
interventions; --: not reported under these definitions.
Parametric geometry denotes controlled numerical edits, not independent
parameter sampling. Pair/Multi: a two-condition core unit/multiple
conditions sharing a base setup. Motion compares cross-condition
motion with reference motion; Consistency checks physical relations
without reference futures, including locality tests. Per-video scores,
score sensitivity, and source-normalized editing error are not counted
as paired-motion evaluation. Edit: video editing.
$^{*}$V2V is evaluated on selected CRONOS models.
\end{minipage}

\end{table}

\section{GeoReact-Bench}
\label{sec:bench}

\subsection{Scenes and Data Split}
GeoReact-Bench comprises 123 videos grouped into
28 scene groups, covering 11 rigid-body interaction
mechanisms. It includes 57 motion-changing pairs and
38 motion-preserving pairs. 
Within each group, each video corresponds to a different
geometric configuration and is independently simulated,
with its own observed prefix and future. All videos in
a pair share a common caption describing the initial
conditions such as "A basketball rolls toward an opening.", without specifying future motion.
GeoReact-Bench is held out from GeoReact-Train at the
scene level, with no overlap in backgrounds.
It covers all nine interaction mechanisms
represented in the GeoReact-Train fine-tuning subset,
accounting for 113 benchmark videos (91.9\%).
The remaining ten videos cover two additional mechanisms,
gap crossing and multibody collision, which are included
in the full GeoReact-Train collection but excluded from
the fine-tuning subset.

\subsection{Reference-Based Motion Metrics}
\label{sec:trajectory_metrics}

Let $g_{wot}$ denote the centroid of the reference
visible instance mask, and $\hat g_{wot}$ the corresponding
predicted center for object $o$ in configuration $w$
at frame $t$.
For usable coordinates, the individual and paired costs are
\begin{align}
e_{wot}
&=\frac{\|\hat g_{wot}-g_{wot}\|_2}{L},
\label{eq:position}\\
q_{abot}
&=\frac{\|(\hat g_{bot}-\hat g_{aot})
-(g_{bot}-g_{aot})\|_2}{L},
\label{eq:response}
\end{align}
where $(a,b)$ denotes a registered reference variant pair,
and $L$ is the diagonal length of the evaluation canvas.
Reference coordinates undergo the same spatial transformation
as the model inputs.

Individual costs penalize unusable predictions and verified
extra instances. Paired costs use $q_{abot}$ plus both
extra-instance penalties when both coordinates are usable;
otherwise, they sum the two individual costs.
$E$ averages costs over reference-valid future frames
for each object, then equally over objects and videos.
For paired metrics, costs are first averaged over common
reference-valid object and frame slots within each pair,
then equally over motion-changing and motion-preserving
pairs to obtain $R_{\rm abs}$ and $D_{\rm geo}$,
respectively. Unusable predictions remain in the
scored slots.
All three errors are multiplied by 100, without temporal warping
or prefix-offset removal.

$\mathrm{TLC}$ reports the mean per-video
percentage of future frames with flagged target anomalies
or protocol-penalized unresolved observations.
Paired errors are interpreted jointly with $E$ and
$\mathrm{TLC}$, since shared prediction errors
can cancel in cross-condition differences.
Full costs and eligibility rules are given in Appendix~\ref{supp:metrics}.

\subsection{Paired Physical Compatibility}
\label{sec:ppc}

PPC complements trajectory errors by assessing whether
paired generated futures are physically compatible with
their visible geometry and observed motion.
The GPT-6-Astra~\cite{openai2026models} judge receives context endpoints,
six sampled generated future frames per video, and
source-motion audit information, without access to
reference futures, relation labels, or model identities.
The judge returns \texttt{PASS}, \texttt{FAIL}, or
\texttt{UNCERTAIN}, with only \texttt{PASS} counted
as a successful judgment.
For the same 95 registered pairs $\mathcal P_V$,
\begin{equation}
\PPC
= \frac{100}{|\mathcal{P}_V|}
\sum_{p\in\mathcal{P}_V}
\mathbf{1}[v_p=\texttt{PASS}],
\label{eq:ppc}
\end{equation}
where $v_p$ denotes the judgment assigned to pair $p$.
The PPC prompt and the results of the human agreement check are given in Appendices~\ref{supp:ppc-prompt-section} and~\ref{supp:metrics}, respectively.

\section{Geometry-Read}
\label{sec:method}

\begin{figure}[!htbp]
    \centering
    \includegraphics[width=\textwidth]{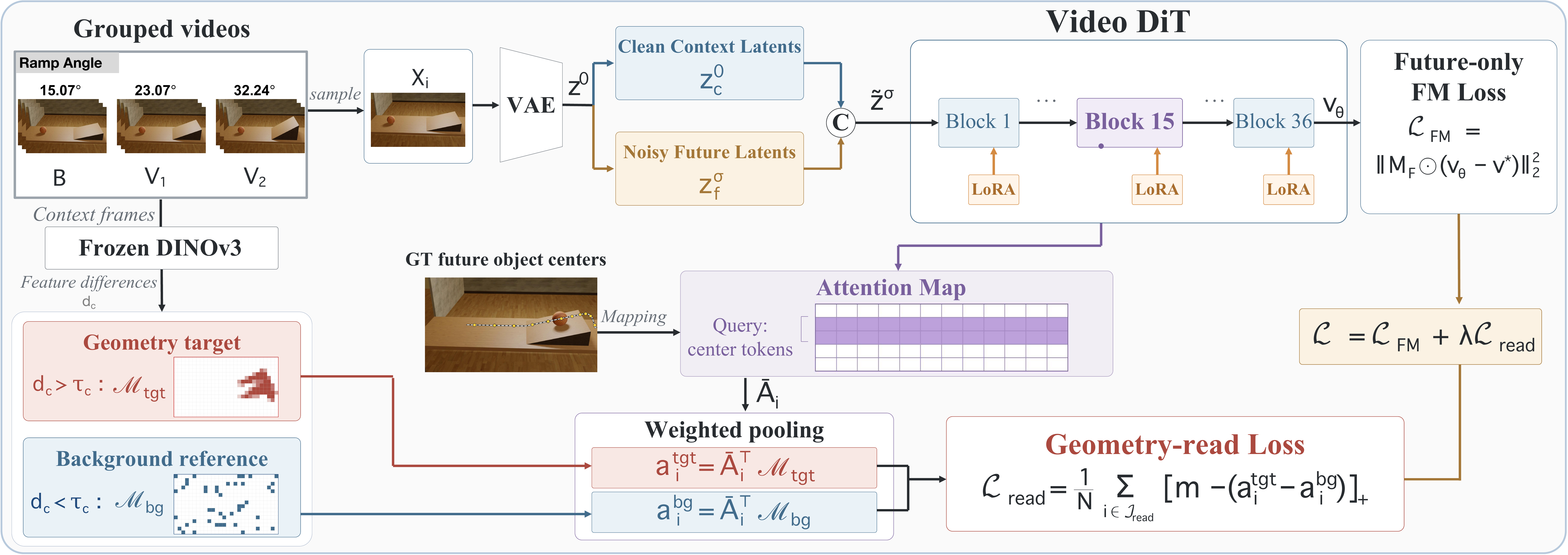}
\caption{
\textbf{Geometry-Read supervision.}
Grouped context differences identify geometry-related
regions, with matched background regions serving as controls.
Future object centers from simulated trajectories select
future queries, whose attention to geometry regions is encouraged
relative to background regions at the selected DiT block.
The resulting geometry-read loss complements future-only
flow matching, with LoRA adapters trained while the
pretrained DiT weights remain frozen.
}
    \label{fig:method}

\end{figure}

\subsection{Read Interface Diagnostics}
\label{sec:read_interface}

\begin{figure}[!htbp]
    \centering
    \includegraphics[width=.85\linewidth]{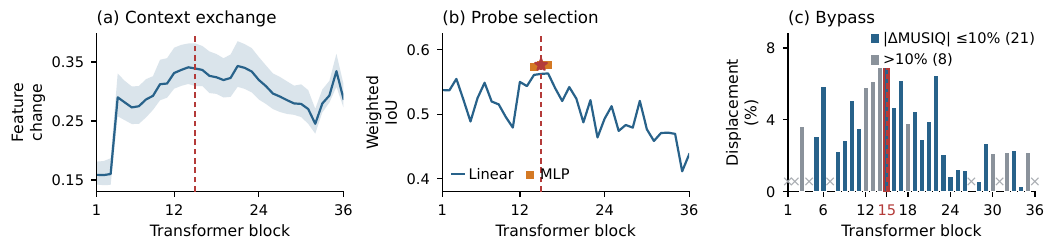}
\caption{
\textbf{Read interface diagnostics on frozen Cosmos-Nano.}
(a) Regional feature responses; shading shows the
interquartile range of group means.
(b) Probe selection scores (weighted top-$45$ IoU).
(c) Mean displacement under block bypass
(\% image diagonal).
Blue/gray bars indicate blocks within/outside the
$10\%$ MUSIQ tolerance; crosses mark excluded blocks.
The red dashed line marks Block~15.
}
    \label{fig:geometry-read-diagnostics}
\end{figure}

We examine how frozen Cosmos-Nano represents context
changes and how its blocks influence generated motion.
Only the diagnostic probe heads are trained.

For context exchange, we swap context latents within
eight training groups while fixing the noisy baseline
future, text condition, and noise level.
At each block, we select the 45 strongest responses
in the mean pairwise cosine distance map and report
their mean weighted by the DINOv3 visual change
reference~\cite{simeoni2025dinov3}.
Several middle blocks show elevated regional responses
(Fig.~\ref{fig:geometry-read-diagnostics}(a)).

A subsequent probe analysis tests whether the DINOv3
reference can be recovered from differences between
corresponding context features.
We split 90 groups from the training pool into disjoint
fitting, selection, and evaluation sets.
Linear probes screen all 36 blocks using selection
scores, followed by MLP probes at the three leading blocks.
Blocks~14--16 have similar MLP selection scores
(Fig.~\ref{fig:geometry-read-diagnostics}(b)).
The selected Block~15 MLP achieves weighted top-$45$
IoU scores of 0.5765 on the selection set and
0.5684 on groups reserved for evaluation.

We also assess motion sensitivity by bypassing complete
blocks with matched inputs and noise.
Among 29 candidates evaluated on 20 source videos,
21 keep the absolute relative change in mean
MUSIQ~\cite{ke2021musiq} within $10\%$ for every video.
Block~15 yields the largest mean displacement of tracked
object centers from the original generation among these
blocks, at $7.81\%$ of the image diagonal
(Fig.~\ref{fig:geometry-read-diagnostics}(c)).
These diagnostics characterize context representations
and sensitivity to block removal.
We use native attention at Block~15 of Cosmos-Nano
for geometry-read supervision.
Matched training ablations evaluate the effect
of adding this supervision.
Detailed protocols and analyses for the other backbones
are provided in Appendix~\ref{supp:diagnostics}.

\begin{table}[!t]
\centering
\footnotesize
\setlength{\tabcolsep}{2.7pt}
\renewcommand{\arraystretch}{1.12}
\caption{\textbf{Cross-backbone evaluation on GeoReact-Bench.}}
\label{tab:main_results}

\begin{tabularx}{\textwidth}{@{}lY*{8}{r}@{}}
\toprule
& & \multicolumn{2}{c}{Conditioned motion}
& \shortstack{Motion\\preservation}
& \shortstack{Target\\integrity}
& \multicolumn{2}{c}{Physical assessment}
& \multicolumn{2}{c}{Video fidelity}\\
\cmidrule(lr){3-4}
\cmidrule(lr){5-5}
\cmidrule(lr){6-6}
\cmidrule(lr){7-8}
\cmidrule(lr){9-10}
\textbf{Backbone} & \textbf{Method}
& $E\downarrow$
& $\Rabs\downarrow$
& $\Dgeo\downarrow$
& $\mathrm{TLC}(\%)\downarrow$
& PPC (\%)$\uparrow$
& \shortstack{Cosmos\\Reason1$\uparrow$}
& LPIPS$\downarrow$
& FVD$\downarrow$\\
\midrule

\multirow{3}{*}{Cosmos-Nano~\cite{nvidia2026cosmos3}}
& Pretrained
& 10.322 & 11.893 & 6.116
& 8.684 & 63.16 & 2.203
& 0.0538 & 475.322\\

& WMReward BoN4~\cite{yuan2026wmreward}
& 10.913 & 12.954 & 9.299
& 5.303 & 63.16 & 2.398
& 0.0498 & 450.498\\

& +GeoReact
& 6.370 & 5.842 & 3.376
& 1.996 & 80.00 & 2.496
& \textbf{0.0369} & 183.879\\

\midrule

\multirow{4}{*}{Wan2.2~\cite{wan2025}}
& V2V Base
& 9.784 & 11.188 & 4.498
& 3.307 & 75.79 & 2.089
& 0.0684 & 202.353\\

& WMReward BoN4~\cite{yuan2026wmreward}
& 12.010 & 17.894 & 6.198
& 5.857 & 72.63 & 2.203
& 0.0684 & 198.210\\

& PhysRVG~\cite{zhang2026physrvg}
& 10.401 & 12.672 & 6.610
& 6.855 & 71.58 & 2.073
& 0.0684 & 199.402\\

& +GeoReact
& 8.289 & 9.319 & 6.194
& 7.687 & 77.89 & 2.610
& 0.0654 & \textbf{154.320}\\

\midrule

\multirow{2}{*}{\shortstack[l]{Cosmos-Predict2.5\\
\cite{nvidia2025worldsimulationvideofoundation}}}
& Pretrained
& 9.873 & 8.399 & 4.024
& 2.568 & 57.89 & \textbf{2.634}
& 0.0973 & 342.557\\

& +GeoReact
& \textbf{6.362} & \textbf{5.240} & \textbf{1.265}
& \textbf{0.388} & \textbf{84.21} & 2.618
& 0.0868 & 269.160\\

\midrule
\midrule

\multirow{2}{*}{LTX-2.3~\cite{hacohen2026ltx2}}
& Pretrained
& 10.057 & 11.847 & 5.339
& 6.728 & 73.68 & 1.951
& 0.1040 & 221.891\\

& +GeoReact
& \textbf{4.960} & \textbf{5.422} & \textbf{2.908}
& \textbf{1.362} & \textbf{87.37} & \textbf{2.707}
& \textbf{0.0448} & \textbf{108.360}\\

\bottomrule
\end{tabularx}

\vspace{2pt}
\begin{minipage}{\textwidth}
\scriptsize\raggedright
Cosmos-Nano, Wan2.2, and Cosmos-Predict2.5 use input frames
0--4 to predict frames 5--48; LTX-2.3 uses frames
0--8 to predict frames 9--48 (zero-based).
The double rule separates these groups;
\textbf{bold} marks the best result within each group.
All Wan2.2 variants use the PhysRVG Stage-1 V2V
checkpoint.
\end{minipage}
\end{table}

\subsection{Geometry Supervision}
\label{sec:spatial_supervision}

Geometry-read supervision encourages future object
tokens to attend to context regions that vary with
scene geometry (Fig.~\ref{fig:method}).
For each training triplet $(B,V_1,V_2)$, we compare
frozen DINOv3 features at corresponding spatial
locations across members.
Averaging the three pairwise cosine distance maps
over the observed frames associated with context
slot $c$ gives $d_c$.
Thresholding at $\tau_c$, resampling to the context
token grid, and excluding moving object projections
yield the geometry target $\mathcal M_{\rm tgt}$.
This target highlights visual changes associated with scene geometry.
We sample a background reference $\mathcal M_{\rm bg}$
from cells outside moving object regions with zero
target weight, matching the total target weight
within each context slot.
Both maps are shared within the group.

For video $X_i\in\{B,V_1,V_2\}$, ground truth future
object centers determine the query indices
$\mathcal Q_i$.
At the designated DiT block (Block~15 for Cosmos-Nano),
$A_{ihqj}$ denotes the attention weight from query $q$
to key $j$ in head $h$ of video $i$.
We preserve the native softmax over all permitted keys,
extract the context columns, and average over heads
and queries in $\mathcal Q_i$ to obtain the context
attention vector $\bar A_i$.
Flattening the region maps of video $i$'s group
over all context tokens gives
\begin{equation}
a_i^r=\bar A_i^\top\mathcal M_r,
\qquad r\in\{\mathrm{tgt},\mathrm{bg}\}.
\label{eq:mass}
\end{equation}
These sums retain the native attention normalization.
We encourage target attention mass to exceed
background attention mass by a margin $m$:
\begin{equation}
\mathcal L_{\rm read}
=
\frac{1}{N}
\sum_{i\in\mathcal I_{\rm read}}
\left[m-(a_i^{\rm tgt}-a_i^{\rm bg})\right]_+,
\label{eq:read}
\end{equation}
where $\mathcal I_{\rm read}$ contains videos with valid
read supervision, $N$ is the full batch size, and
$[x]_+=\max(x,0)$.
Gradients flow through the native query and key computations.

\paragraph{Joint training.}
A frozen VAE encodes $X_i$ into clean video latents
$z^0=[z_c^0;z_f^0]$, where brackets denote concatenation
along time.
Given Gaussian noise $\epsilon$ and noise level $\sigma$,
we keep context latents clean and construct
$z_f^\sigma=(1-\sigma)z_f^0+\sigma\epsilon_f$,
where $\epsilon_f$ is the future component of $\epsilon$.
The DiT receives
$\tilde z^\sigma=[z_c^0;z_f^\sigma]$.
Group members share $\epsilon_f$ and $\sigma$
but are processed independently with their own
clean latents and velocity targets.

Let $M_F$ denote the binary mask of future latents.
The flow matching loss $\mathcal L_{\rm FM}$
~\cite{lipman2023flowmatching,liu2023rectified}
compares $v_\theta$ with $v^\star=\epsilon-z^0$
where $M_F=1$, retaining each backbone's native
loss reduction.
Following ordinary flow matching adaptation,
grouped training minimizes
\begin{equation}
\mathcal L
=
\mathcal L_{\rm FM}
+\lambda\mathcal L_{\rm read},
\label{eq:total_loss}
\end{equation}
where $\lambda$ controls the read supervision strength.
We optimize LoRA adapters~\cite{hu2022lora} across
all DiT blocks while keeping pretrained weights fixed.
Region maps and future object centers are used only
for training supervision; inference uses the standard
continuation sampler.
Region construction, query selection, and implementation
details for each backbone are provided in Appendix~\ref{supp:geometry-supervision}.

\begin{figure}[!t]
\centering
\includegraphics[width=\textwidth]{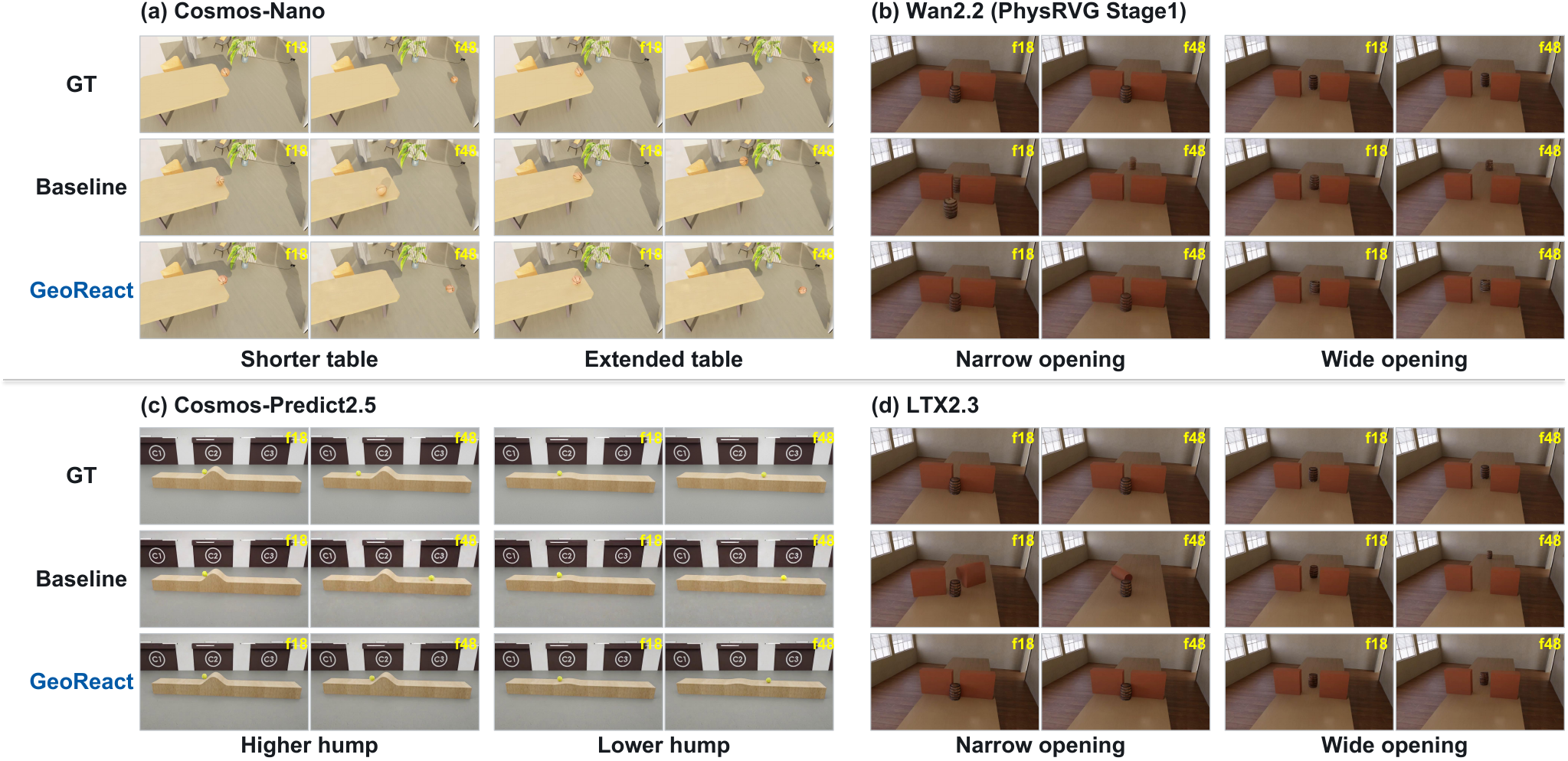}
\caption{\textbf{Geometry-dependent motion across four backbones.}
Rows show simulation ground truth (GT), the baseline,
and GeoReact.
Baselines are Pretrained in (a,c,d) and V2V Base in (b).
Model outputs use the checkpoints in
Table~\ref{tab:main_results} with seed 42.
Frames 18 and 48 (zero-based) correspond to
0.75\,s and 2.00\,s from the video start at 24 fps.}
\label{fig:qualitative-four}
\end{figure}

\section{Experiments}

\subsection{Experimental Setup}
\label{sec:experiments}

\paragraph{Training configuration.}
We fine-tune all backbones on a subset of 570 groups
(1,710 videos) from GeoReact-Train, covering nine
interaction mechanisms. Each group consists of one
baseline and two geometric variants.
We use LoRA ($r=32$, $\alpha=64$), with pretrained
weights frozen.
Adapters are applied to generation-branch attention
and MLP projections in Cosmos-Nano; self-attention,
cross-attention, and MLP projections in Wan2.2~\cite{wan2025} and
Cosmos-Predict2.5~\cite{nvidia2025worldsimulationvideofoundation}; and attention projections in LTX-2.3~\cite{hacohen2026ltx2}.
+GeoReact uses 1000 ordinary flow-matching updates
followed by 1000 grouped updates with Geometry-Read.
Batch sizes are 8 videos and 2 groups (6 videos),
respectively, with shared noise and noise levels
within each group. We use $896\times512$ resolution,
except for Wan2.2 ($832\times480$).
For Wan2.2, all methods start from the PhysRVG~\cite{zhang2026physrvg}
Stage-1 V2V checkpoint: V2V Base uses it directly,
PhysRVG adds its Stage-2 LoRA, and +GeoReact uses
our trained LoRA. 
Geometry-Read is applied at
Blocks 15, 3, 10, and 15 for Cosmos-Nano, Wan2.2,
Cosmos-Predict2.5, and LTX-2.3, respectively. 
Further
implementation details are provided in Appendices~\ref{supp:geometry-supervision} and~\ref{supp:inference}.

\paragraph{Evaluation protocol and metrics.}
We report the GeoReact-Bench metrics defined in
Sec.~\ref{sec:bench}.
PPC is evaluated by GPT-6-Astra~\cite{openai2026models} on all 95 pairs.
For external evaluation, we report the official
metrics of CRONOS~\cite{begiristain2026cronos}
and Physics-IQ Verified~\cite{radsch2026physicsiqverified}.
Cosmos-Reason1~\cite{nvidia2025cosmosreason1} provides an auxiliary physical assessment,
while LPIPS~\cite{zhang2018lpips} and
FVD~\cite{unterthiner2018fvd} measure video fidelity.
LPIPS is computed over the complete video.

\subsection{Main Results}\label{sec:main-results}

\paragraph{Quantitative results.}
GeoReact improves geometry-conditioned motion prediction
across all four backbones (Table~\ref{tab:main_results}).
Within each backbone, it achieves the lowest $E$ and
$\Rabs$ and the highest PPC.
Relative to the corresponding baselines, $\Rabs$ decreases
by 16.7\%--54.2\%, while PPC increases by 2.1--26.3
percentage points.
These results demonstrate the effectiveness of
GeoReact in predicting how motion changes with
geometry, with improvements in both trajectory accuracy
and paired response assessment.

The response gains also coincide with lower $\Dgeo$ and
$\mathrm{TLC}$ on Cosmos-Nano, Cosmos-Predict2.5, and LTX-2.3,
indicating better preservation under motion-irrelevant
edits and improved target integrity.
Wan2.2 shows a tradeoff: response accuracy improves,
but preservation and integrity errors increase.
Beyond motion response accuracy, GeoReact also improves
visual fidelity, reducing both LPIPS and FVD across
all four backbones.

\paragraph{Qualitative results.}
Fig.~\ref{fig:qualitative-four} illustrates how GeoReact
improves motion response under
geometric changes.
In (a), the Cosmos-Nano baseline produces implausible
trajectories under both table configurations, such as
turning back toward the table interior on the shorter table.
GeoReact predicts falling in both cases, with later
departure from the extended table, capturing how
support extent affects motion timing.
In (c), given the same incoming motion, the Cosmos-Predict2.5
baseline predicts traversal over both humps and reaches
nearly the same position at frame 48, failing to capture
how hump height affects the resulting motion.
GeoReact instead recovers rollback at the higher hump
and traversal of the lower one, reflecting that a change
in geometry can alter the motion outcome.
In (b) and (d), the baselines fail to respect the
motion constraints imposed by the opening geometry.
At the narrow opening, Wan2.2 generates an additional
barrel instance and incorrectly predicts passage
through the barrier.
LTX-2.3 instead deforms the stationary barriers.
GeoReact keeps the barrel blocked at the narrow
opening and allows further forward motion at the
wider one.

\subsection{Ablation Study}
\label{sec:ablation}

\begin{table}[!t]
\centering
\scriptsize
\setlength{\tabcolsep}{2pt}
\renewcommand{\arraystretch}{1.16}
\caption{\textbf{Geometry-Read ablations on Cosmos-Nano.}
All adapted checkpoints use LoRA in all 36 blocks.
Each step-1000 checkpoint is continued with grouped FM,
with or without Read, to step 2000.
Steps count total adaptation updates; bold compares
the two continuations within each group.}
\label{tab:ablation_read}

\begin{tabular*}{\linewidth}{@{\extracolsep{\fill}}
>{\raggedright\arraybackslash}p{2.05cm}*{6}{c}@{}}
\toprule
\textbf{Method} & \textbf{Step}
& $E\downarrow$
& $\Rabs\downarrow$
& $\Dgeo\downarrow$
& \shortstack{$\mathrm{TLC}$\\$(\%)\downarrow$}
& \shortstack{PPC\\$(\%)\uparrow$}\\
\midrule

Pretrained & --
& 10.322 & 11.893 & 6.116
& 8.684 & 63.16\\

\midrule

Ordinary FM & 1000
& 8.936 & 10.929 & 8.259
& 4.638 & 78.95\\

w/o Read & 2000
& 6.412 & 6.960 & \textbf{3.188}
& \textbf{1.349} & \textbf{81.05}\\

w/ Read (ours) & 2000
& \textbf{6.370} & \textbf{5.842} & 3.376
& 1.996 & 80.00\\

\midrule

Grouped FM & 1000
& 7.656 & 6.501 & 4.163
& 1.256 & 72.63\\

w/o Read & 2000
& 6.730 & 6.979 & 3.996
& \textbf{1.589} & \textbf{83.16}\\

w/ Read & 2000
& \textbf{6.497} & \textbf{5.906} & \textbf{3.844}
& 1.755 & 78.95\\

\bottomrule
\end{tabular*}
\end{table}

We evaluate Geometry-Read on Cosmos-Nano using two
initialization settings (Table~\ref{tab:ablation_read}).
The model is initialized with 1000 updates of either
ordinary FM or grouped FM. Ordinary FM uses eight
independently sampled videos per update; grouped FM uses
two three-video groups per update, with shared noise and
noise levels within each group.
Both use the standard FM loss.
From each initialization, we compare two further
1000-update training runs: grouped FM alone and
grouped FM with Geometry-Read. Both runs use identical
batches of two three-video groups, noise samples, and
optimization settings, differing only in the addition
of the Geometry-Read loss.

\paragraph{Quantitative results.}
Adding Read reduces $\Rabs$ from 6.960 to 5.842 (16.1\%)
after ordinary-FM initialization and from 6.979 to 5.906
(15.4\%) after grouped-FM initialization, while also
lowering individual trajectory error $E$ in both settings.
These matched ablations demonstrate the effectiveness
of Geometry-Read in predicting how motion changes across
geometric conditions, improving response accuracy beyond
grouped-FM adaptation alone.
Compared with the matched FM controls, Read increases
$\Dgeo$ after ordinary-FM initialization and decreases
it after grouped-FM initialization, while $\mathrm{TLC}$
increases in both.
PPC records net decreases of one and four passing pairs
out of 95, respectively.

At step 1000, grouped FM has lower continuous errors,
while ordinary FM shows larger response-error reductions
during subsequent adaptation.
The two Read checkpoints reach similar final $\Rabs$.
We adopt the ordinary-FM-initialized Read checkpoint
for the main Cosmos-Nano comparison, as it achieves
lower $E$, $\Rabs$, and $\Dgeo$, and slightly higher PPC
than its grouped-FM-initialized counterpart, despite
higher $\mathrm{TLC}$.

\begin{figure}[!t]
\centering
\includegraphics[width=\textwidth]{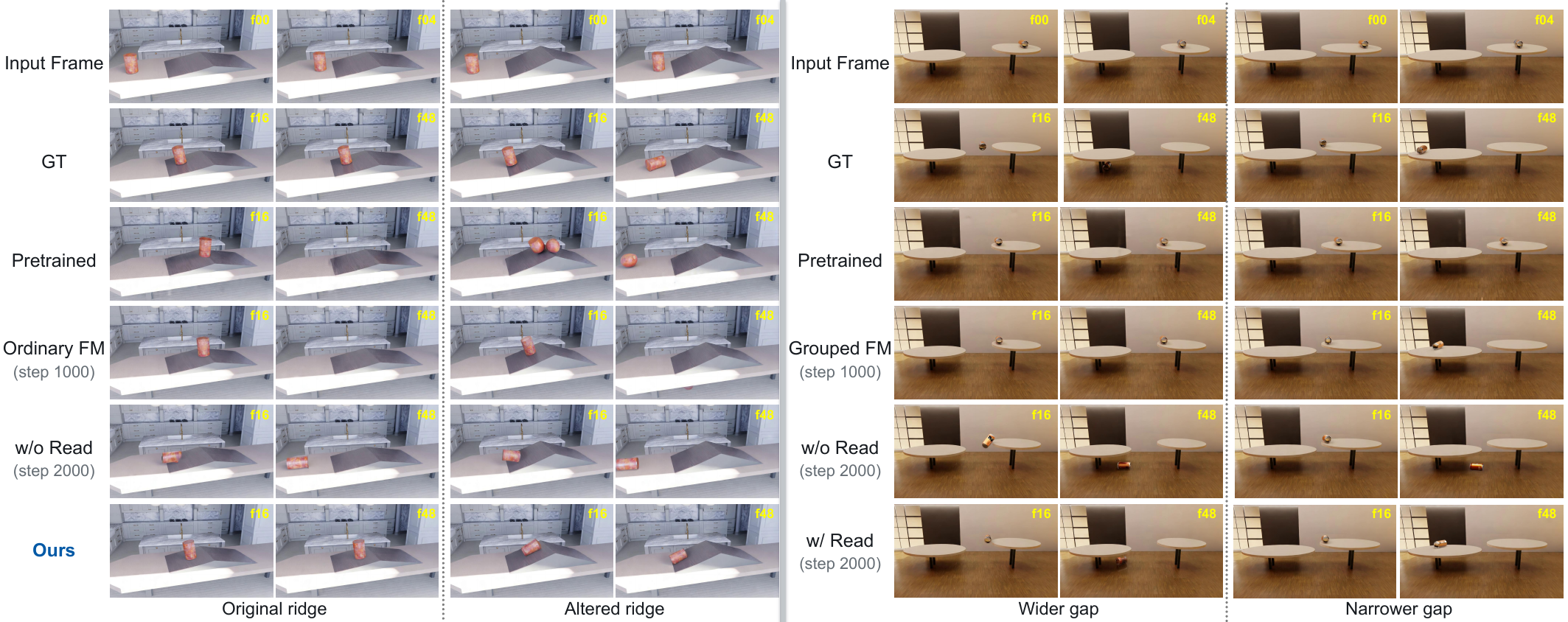}
\caption{\textbf{Qualitative geometry-read ablations on Cosmos-Nano.}
The left and right examples use ordinary-FM and grouped-FM
initialization, respectively, matching the two groups in
Table~\ref{tab:ablation_read}.
The step-1000 initializations and their matched step-2000
continuations are shown alongside ground truth and the
pretrained baseline.
The input row shows frames 0 and 4; all other rows show
frames 16 and 48.}
\label{fig:ablation_read_qualitative}
\end{figure}

\paragraph{Qualitative results.}
Fig.~\ref{fig:ablation_read_qualitative} compares the
matched step-2000 continuations.
In the left example, the context shows the object moving
slowly uphill.
The w/o Read continuation predicts tipping on both ridges.
Ours correctly predicts remaining upright on the original
ridge and tipping on the altered ridge.
In the right example, the w/o Read continuation predicts
falling for both gap widths,
whereas the w/ Read continuation predicts falling through
the wider gap and reaching the receiving table across
the narrower gap.
These examples show that adding Geometry-Read recovers these differences,
illustrating its effectiveness in conditioning motion
predictions on scene geometry.

\subsection{Evaluation on Other Benchmarks}
\label{sec:cross_benchmark}

\begin{table}[!t]
\centering
\scriptsize
\setlength{\tabcolsep}{2pt}
\renewcommand{\arraystretch}{1.16}
\caption{
\textbf{Cross-benchmark evaluation of Cosmos-Nano with GeoReact.}
\textbf{Bold} indicates improvement over the baseline.
}
\label{tab:cross_benchmark}

\textbf{(a) CRONOS}
\vspace{2pt}

\resizebox{\columnwidth}{!}{
\begin{tabular}{lccccccc}
\toprule
\textbf{Method}
& \shortstack{Success Rate (\%)$^\dagger$ $\uparrow$}
& \shortstack{Background Stability \\(MSE)$\downarrow$}
& \shortstack{Motion Similarity$\uparrow$}
& \shortstack{Appearance Stability$\uparrow$}
& \shortstack{3D Shape Stability \\(CD)$\downarrow$}
& \shortstack{Physical Plausibility$^\dagger$ $\uparrow$}
& \shortstack{Object \\Disappearance$\downarrow$}\\
\midrule

Cosmos-Nano
& 16.89 & 0.004746 & 0.6252 & 0.5154
& 0.011398 & 0.9380 & 0.04444\\

+GeoReact
& \textbf{27.56} & \textbf{0.002167}
& \textbf{0.6845} & \textbf{0.5522}
& \textbf{0.007870} & \textbf{0.9424}
& \textbf{0.00889}\\
\bottomrule
\end{tabular}
}
\parbox{\columnwidth}{
\scriptsize
$^\dagger$Qwen3.8-Omni-Flash~\cite{qwen2026omni38} replaces Qwen3-VL-32B-Instruct~\cite{Qwen3-VL}
for CRONOS Physical Plausibility and Success Rate.
}
\par\vspace{6pt}

\textbf{(b) Physics-IQ Verified}
\vspace{2pt}

\resizebox{0.8\columnwidth}{!}{
\begin{tabular}{lccccc}
\toprule

\textbf{Method}
& \shortstack{Verified Score (0--100)$\uparrow$}
& \shortstack{Spatiotemporal Score$\uparrow$}
& \shortstack{Spatial Score$\uparrow$}
& \shortstack{Weighted Spatial Score$\uparrow$}
& \shortstack{MSE Score$\uparrow$}\\
\midrule

Cosmos-Nano
& 51.85 & 0.484496 & 0.645745
& 0.549175 & 0.394740\\

+GeoReact
& \textbf{56.26} & \textbf{0.554768}
& \textbf{0.668539} & \textbf{0.575217}
& \textbf{0.451924}\\

\bottomrule
\end{tabular}
}

\vspace{2pt}
\end{table}

We evaluate pretrained Cosmos-Nano and +GeoReact on
CRONOS~\cite{begiristain2026cronos} and
Physics-IQ Verified~\cite{
radsch2026physicsiqverified}.
Both benchmarks use the same seed and official metric
implementations, with the CRONOS VLM replacement noted
in Table~\ref{tab:cross_benchmark}.
CRONOS uses one sample per case (675 cases), with five
context and 44 future frames.
For Physics-IQ Verified, we use
three-second prefixes and remove the first 69 of 189
output frames to produce 120-frame submissions.

As shown in Table~\ref{tab:cross_benchmark},
Cosmos-Nano+GeoReact improves all reported metrics
on both benchmarks. On CRONOS, Success Rate increases
from 16.89\% to 27.56\%, and Motion Similarity
from 0.6252 to 0.6845.
On Physics-IQ Verified, the Verified Score
increases from 51.85 to 56.26, with the spatiotemporal
component score improving from 0.4845 to 0.5548.
These results provide evidence of transfer beyond
GeoReact-Bench, covering simulated counterfactual
scenes in CRONOS and real-world physical observations
in Physics-IQ Verified.

\section{Limitations and Discussion}

GeoReact currently focuses on controlled geometric variations
in simulated rigid-body scenes, with limited coverage of
motion patterns and interaction types.
Future work will extend both GeoReact-Train and
GeoReact-Bench to cover more diverse motion patterns
and physical interactions, including non-rigid object
motion and deformation and
complex multi-object interactions.
The expanded benchmark will also broaden evaluation on
unseen motion and interaction categories.
At the modeling level, the current approach does not
explicitly model how scene geometry and physical
interactions determine future trajectories.
Incorporating explicit geometric and physical state
representations is a promising direction for future work.

\section{Conclusion}

In this work, we introduce \textbf{GeoReact}, a framework for
learning and evaluating physical video continuation
under the constraints imposed by scene geometry.
GeoReact-Train provides grouped geometric variations
and independently simulated futures for training,
while GeoReact-Bench assesses whether models accurately predict trajectories, respond to geometry changes, preserve motion under irrelevant changes, and maintain paired physical compatibility.

We further introduce Geometry-Read, a spatial attention
objective applied during training that uses feature
differences across geometric conditions to supervise
how future tokens attend to context tokens.
Experiments with four video models demonstrate
improvements in trajectory accuracy, paired response
accuracy, and paired physical compatibility on
GeoReact-Bench.
Cosmos-Nano adapted with GeoReact outperforms
its pretrained baseline on both CRONOS and Physics-IQ Verified,
demonstrating transfer to broader counterfactual and real-world physical
scenes.

\label{maintext:end}

\clearpage
\FloatBarrier
\bibliographystyle{plainnat}
\bibliography{main}

\input{appendix}
\end{document}

%% file: appendix.tex
\clearpage
\beginappendix
\setcounter{figure}{0}
\setcounter{table}{0}
\setcounter{equation}{0}
\renewcommand{\thefigure}{S\arabic{figure}}
\renewcommand{\thetable}{S\arabic{table}}
\renewcommand{\theequation}{S\arabic{equation}}
\renewcommand{\theHfigure}{app.\arabic{figure}}
\renewcommand{\theHtable}{app.\arabic{table}}
\renewcommand{\theHequation}{app.\arabic{equation}}
\captionsetup{hypcap=false}
\startcontents[app]
\section*{Appendix Contents}
\printcontents[app]{}{1}{\setcounter{tocdepth}{1}}

\section{GeoReact-Train}
\label{supp:benchmark}

GeoReact-Train contains approximately 1.5K groups and 6.3K videos
across 16 interaction mechanisms, listed in
Table~\ref{supp:tab:full-train-distribution}.
For training, we use a subset of 570 groups (1,710 videos)
covering 9 interaction mechanisms. Table~\ref{supp:tab:training}
reports the number of training groups for each mechanism.

\begin{figure}[!htbp]
\centering
\includegraphics[width=\textwidth]{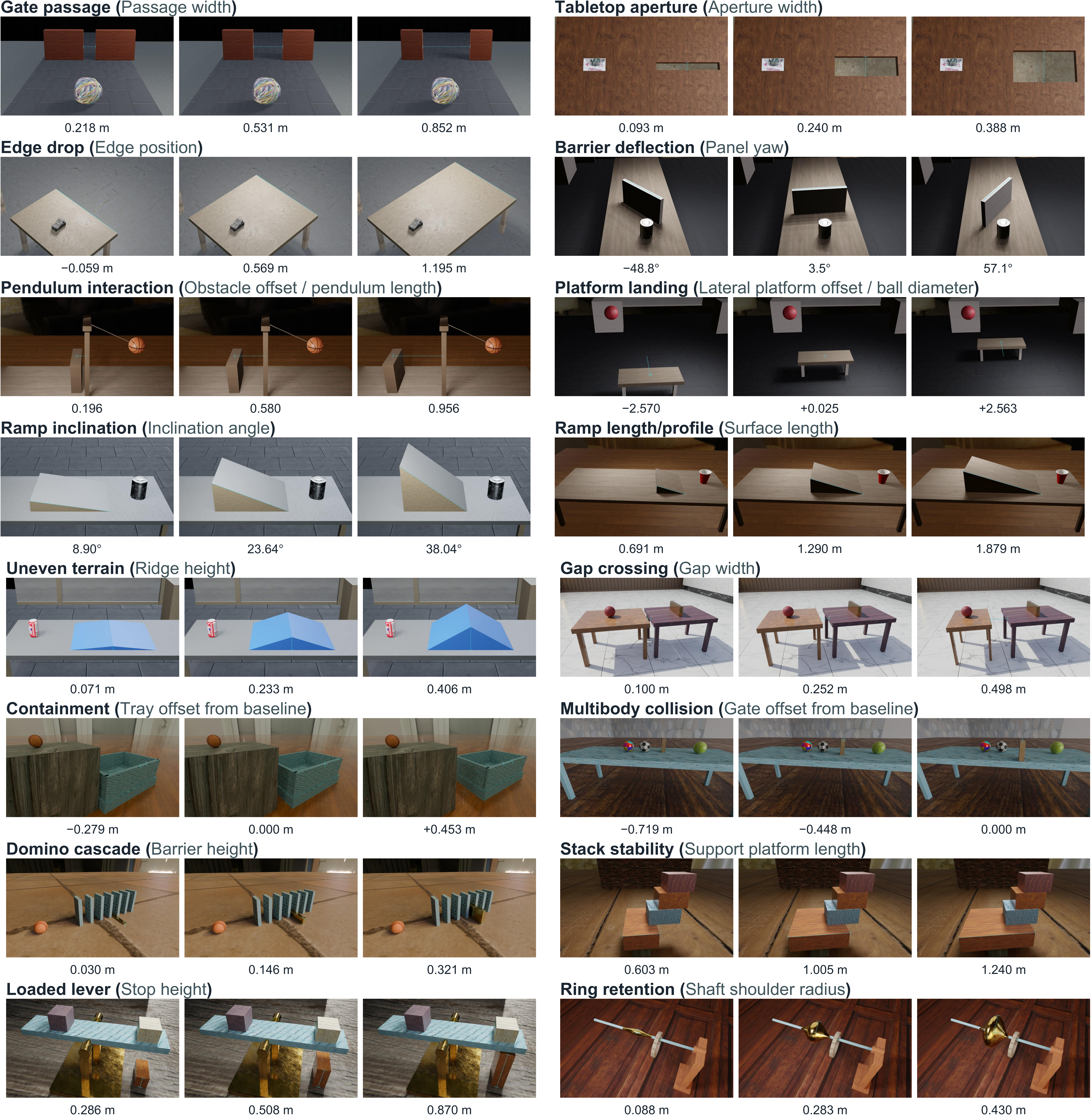}
\caption{\textbf{Geometric controls in GeoReact.}
Each triplet shows initial frames of the same scene. The label in parentheses
names the geometric property varied across the three configurations from the same scene group.
Inspired by prior studies~\cite{li2026geometry,li2026geoflip}, we include gap crossing and multibody collision among the interaction mechanisms in GeoReact-Train.
}
\label{supp:fig:train-triplets}
\end{figure}

\paragraph{Baseline scene generation.}
The object pool contains 70 assets: 11 spherical, 29 box-shaped,
15 cylindrical, and 15 irregular. Scene settings are drawn from
51 background configurations, 42 surface materials, 32 material
palettes, 21 lighting setups, 24 color entries, and three material
sets for printed cylinders. We select a camera view for each
interaction and keep the view, appearance, moving object identities,
and initial object states fixed within each group.
We simulate each baseline in PyBullet~\cite{coumans2020pybullet}
with gravity set to $9.81\,\mathrm{m/s^2}$ and 100 solver
iterations. Moving bodies use sphere, box, cylinder, or compound
collision proxies. After checking stability and contacts, we render
49 RGB frames at 24\,fps in Blender 3.4.0 using EEVEE or Cycles.

\begin{table}[!htbp]
\centering
\small
\setlength{\tabcolsep}{5pt}
\renewcommand{\arraystretch}{1.12}
\caption{\textbf{Composition of GeoReact-Train.}}
\label{supp:tab:full-train-distribution}
\begin{tabularx}{\columnwidth}{@{}>{\raggedright\arraybackslash}Xrr@{}}
\toprule
Interaction mechanism & Groups & Videos \\
\midrule
Gate passage         & 182 &  758 \\
Tabletop aperture    & 190 &  830 \\
Edge drop            & 119 &  402 \\
Barrier deflection   & 181 &  803 \\
Pendulum interaction & 120 &  426 \\
Platform landing     & 123 &  474 \\
Ramp inclination     & 303 & 1333 \\
Ramp length/profile  & 119 &  595 \\
Uneven terrain       & 108 &  419 \\
Gap crossing         &  11 &   65 \\
Containment          &   8 &   39 \\
Multibody collision  &  13 &   68 \\
Domino cascade       &   9 &   43 \\
Stack stability      &   8 &   42 \\
Loaded lever         &  14 &   74 \\
Ring retention       &   3 &   15 \\
\midrule
\textbf{Total} & \textbf{1511} & \textbf{6386} \\
\bottomrule
\end{tabularx}
\end{table}

\begin{table}[!htbp]
\centering
\small
\setlength{\tabcolsep}{3pt}
\renewcommand{\arraystretch}{1.12}
\caption{\textbf{Composition of the fine-tuning subset.}}
\label{supp:tab:training}
\begin{tabularx}{\columnwidth}{@{}>{\raggedright\arraybackslash}X
    >{\raggedright\arraybackslash}p{.34\columnwidth}r@{}}
\toprule
Interaction mechanism & Geometric control & Groups \\
\midrule
Gate passage & Passage width & 64 \\
Tabletop aperture & Aperture width & 62 \\
Edge drop & Support endpoint & 63 \\
Barrier deflection & Panel yaw & 64 \\
Pendulum interaction & Obstacle offset or pendulum length & 65 \\
Platform landing & Lateral platform offset & 61 \\
Ramp inclination & Ramp inclination & 64 \\
Ramp length/profile & Surface length & 63 \\
Uneven terrain & Ridge height & 64 \\
\midrule
\textbf{Total} & & \textbf{570} \\
\bottomrule
\end{tabularx}
\end{table}

\paragraph{Geometry proposals and interventions.}
For each proposal round, we randomly select GPT-6 Luna or GPT-6.1
Terra. Fig.~\ref{supp:fig:geometry-proposal-prompt} gives the prompt and
output schema.
The model receives baseline frames 0, 4, 12, 20, 36, and 48,
their object-ID annotations (shown in Fig.~\ref{supp:fig:geometry-proposal-input}), and the simulator's catalog of editable
properties. It proposes
up to six object--property pairs, with one or two nonoverlapping
intervals of candidate values per pair.
A seeded sampler draws the new value from the proposed
intervals, enforcing a minimum separation from the baseline value
and from earlier values sampled for the same property. We update
the object's collision and rendering geometry together, then
simulate and render the variant independently using the remaining
baseline settings.

\paragraph{Curation and annotations.}
We screen 22.5K candidate videos from 2.6K baseline scenes in three
stages (Fig.~\ref{fig:train_bench_overview} of the main paper). 
Physical validity checks include verifying that each variant differs
from its baseline in only one geometric parameter, that initial states
are valid, and that penetration is below 3\,mm. The visibility stage
considers criteria such as whether the geometric change is discernible
and whether the target objects and their interaction are visible.
Final checks include detecting discrepancies between simulation and
rendering and removing near-duplicate videos.
These stages reject 23\%, 33\%,
and 16\% of the initial pool, respectively, leaving 6,386 videos
in 1,511 groups.
We label each retained variant as motion-changing (E) or
motion-preserving (G) by comparing its simulated object trajectories
with those of its baseline. Each RGB video is accompanied by object
masks, 2D and 3D trajectories, poses, velocities, contact records,
scene metadata, and intervention records.

\section{GeoReact-Bench}
\label{supp:bench-data}

\subsection{Data Separation}
\begin{figure}[!htbp]
\centering
\includegraphics[width=\textwidth]{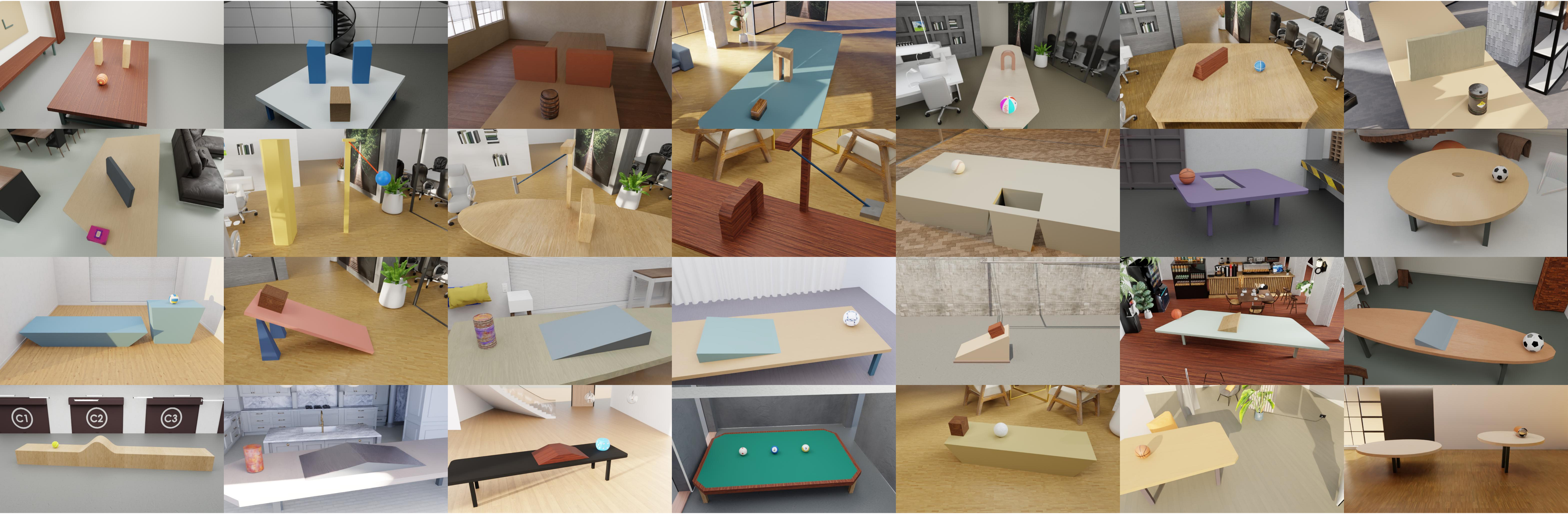}
\caption{\textbf{GeoReact-Bench scene groups.}
The grid contains one frame per group, taken at RGB frame~0 of its
designated anchor video.}
\label{supp:fig:bench-anchors}
\end{figure}

GeoReact-Bench contains 123 videos in 28 scene groups.
These groups share no base configurations (scene layout
and initial object states) or backgrounds with GeoReact-Train.
As shown in Table~\ref{supp:tab:benchmark},  
GeoReact-Bench covers all 9 interaction mechanisms represented in the fine-tuning
subset, plus two additional mechanisms from the full GeoReact-Train
collection (gap crossing and multibody collision).
Videos in each group share an initial-condition caption.
Fig.~\ref{supp:fig:bench-anchors} shows each group's initial anchor frame.

\begin{table}[!htbp]
\centering
\caption{\textbf{Composition of GeoReact-Bench}.
B denotes baseline videos, E denotes motion-changing variants,
and G denotes motion-preserving variants.}
\label{supp:tab:benchmark}
\begin{tabular}{@{}lrrrrr@{}}
\toprule
Interaction mechanism & Groups & B & E & G & Videos\\
\midrule
Gate passage & 5 & 5 & 8 & 9 & 22 \\
Tabletop aperture & 3 & 3 & 5 & 3 & 11 \\
Edge drop & 2 & 2 & 4 & 3 & 9 \\
Barrier deflection & 3 & 3 & 10 & 3 & 16 \\
Pendulum interaction & 3 & 3 & 3 & 4 & 10 \\
Platform landing & 1 & 1 & 5 & 1 & 7 \\
Ramp inclination & 3 & 3 & 5 & 4 & 12 \\
Ramp length/profile & 3 & 3 & 5 & 5 & 13 \\
Uneven terrain & 3 & 3 & 7 & 3 & 13 \\
Gap crossing & 1 & 1 & 3 & 1 & 5 \\
Multibody collision & 1 & 1 & 2 & 2 & 5 \\
\midrule
Total & 28 & 28 & 57 & 38 & 123 \\
\bottomrule
\end{tabular}
\end{table}

\subsection{Metrics}
\label{supp:metrics}

\paragraph{Reference-based motion metrics
($E$, $R_{\mathrm{abs}}$, and $D_{\mathrm{geo}}$).}
We score corresponding future frames on the aligned evaluation canvas, using frames 9--48 for LTX-2.3 and 5--48 for the other three backbones.
All distances use absolute image coordinates on the aligned canvas
and are normalized by its diagonal $L=\sqrt{W^2+H^2}$, where $W$
and $H$ are the canvas width and height. For Wan2.2, we resize
reference frames to $840\times480$ and crop four pixels from each
of the left and right edges to obtain the $832\times480$ canvas.

For object $o$ in configuration $w$ at frame $t$, the reference
center $g_{wot}$ is the centroid of its reference visible instance
mask. A reference observation is valid if the mask contains at
least 16 pixels. The corresponding predicted center
$\widehat g_{wot}$ comes from the primary generated instance.
We associate detections with prior reliable predicted positions,
using one-to-one assignment when detections compete. Tracking gaps
remain unresolved.

Let $r_{wot}=1$ if the predicted center is usable and $0$ otherwise,
and let $n^+_{wot}$ count verified extra instances. For each
reference-valid observation, the full individual cost uses
$e_{wot}$ from Eq.~(1) of the main paper:
\begin{equation}
 c_{wot} =
 \begin{cases}
 e_{wot}+n^+_{wot}, & r_{wot}=1,\\
 1+n^+_{wot},       & r_{wot}=0.
 \end{cases}
 \label{supp:eq:individual-cost}
\end{equation}
For $E$, we first average $c_{wot}$ over reference-valid future
frames for each object. We then average equally over objects
within each video and equally over videos.

For a registered reference--variant pair $(a,b)$, we score object
$o$ at frame $t$ if its reference observations are valid in both
configurations at both $t$ and frame~4. When both predicted centers are usable,
$q_{abot}$ from Eq.~(2) of the main paper compares the predicted
position difference $\widehat g_{bot}-\widehat g_{aot}$ with the
reference difference $g_{bot}-g_{aot}$ at the same frame.
The full pair cost is
\begin{equation}
 c^{\mathrm{pair}}_{abot} =
 \begin{cases}
 q_{abot}+n^+_{aot}+n^+_{bot}, & r_{aot}=r_{bot}=1,\\
 c_{aot}+c_{bot},               & \text{otherwise}.
 \end{cases}
 \label{supp:eq:pair-cost}
\end{equation}
We average this cost over eligible object--frame observations
within each pair, then equally over the 57 motion-changing pairs
for $R_{\mathrm{abs}}$ or the 38 motion-preserving pairs for
$D_{\mathrm{geo}}$. All three metrics are multiplied by 100.

\paragraph{Target integrity (TLC).}
For video $w$, let $\mathcal F_w$ be its scored future frames.
Within $\mathcal F_w$, let $\mathcal A_w$ contain frames with at
least one target anomaly flag and $\mathcal U_w$ frames with at
least one penalized unresolved target observation. The percentage
of affected frames is
\begin{equation}
 \mathrm{TLC}(w)
 = 100\,\frac{|\mathcal A_w\cup\mathcal U_w|}{|\mathcal F_w|}.
\end{equation}
Each frame counts once even if it has multiple flags. We report
the mean of $\mathrm{TLC}(w)$ over all 123 videos.

Anomaly flags mark frames with a candidate extra instance or evidence that the target has disappeared. Only
verified extra instances contribute to $n^+_{wot}$ in the
trajectory costs. Unresolved observations include cases where
the target's identity, presence, or tracking is ambiguous.

In three registered hole-passage reference videos, the target
has zero visible pixels in frames 31--48, 18--48, and 21--48,
respectively. We waive only the tracking-absence flag during
these intervals. The frames remain in $\mathcal F_w$, and all
other flags still apply.

\paragraph{Paired physical compatibility (PPC).}
\label{supp:ppc}

GPT-6-Astra~\cite{openai2026models} judges the specified relationship between generated
futures using visible geometry and the verified source-motion
conditions of the pair. Each image sheet contains one row per video.
The first two entries below are context endpoints and the remaining
six are generated frames.
\begin{align*}
 \text{Nano/Wan/Predict2.5: }&\{0,4;8,16,24,32,40,48\},\\
 \text{LTX: }&\{0,8;9,16,24,32,40,48\}.
\end{align*}

The judge also receives the task entities, the comparison target and
a scene-specific observation description. The input is restricted to
these images and task instructions. We use temperature 0, top-$p$
0.95, a 1,800-token output limit and high image detail.

PASS requires a readable relationship supported by the visible geometry
and stated conditions. FAIL requires a specific physical contradiction.
UNCERTAIN identifies missing evidence about an essential observation,
condition or object correspondence. PPC is the percentage of PASS
verdicts over all 95 pairs. Appendix~\ref{supp:ppc-prompt-section} provides the PPC evaluation prompt
for the gate example.

\textbf{Agreement with human review.}
We randomly selected two sets of results from the main experiments
and manually reviewed all 95 pairs in each set. For the binary decision
used to compute PPC (PASS versus non-PASS), human and automated verdicts
agreed on 84/95 pairs (88.42\%) in one set and 86/95 (90.53\%) in the
other. Exact agreement across all three verdicts was 84/95 (88.42\%)
and 81/95 (85.26\%), respectively.

\paragraph{Other Metrics.} LPIPS~\cite{zhang2018lpips} uses all 49 frames, including the context.
FVD~\cite{unterthiner2018fvd} compares the generated and reference
video distributions for the 123 cases. We use
\nolinkurl{nvidia/Cosmos-Reason1-7B}~\cite{nvidia2025cosmosreason1}
to score the physical plausibility of individual videos.

\section{Read Interface Diagnostics}\label{supp:diagnostics}
\subsection{Context Exchange}

For the Cosmos-Nano analysis in Fig.~\ref{fig:geometry-read-diagnostics}(a) of the main
paper, we use eight GeoReact-Train groups with matched
source motion.
Each group contains a baseline $B$ and two geometric
variants $V_1,V_2$. 
For each of two Gaussian noise draws at $\sigma=5/6$,
we construct the noisy baseline future
$z_f^\sigma=(1-\sigma)z_f^0+\sigma\epsilon_f$,
where $z_f^0$ is the clean future latent of $B$.
We exchange the clean context latents $z_c^0$ while
keeping the noisy future, baseline text condition,
and noise level fixed.

\begin{figure}[!htbp]
  \centering
  \includegraphics[width=\textwidth]{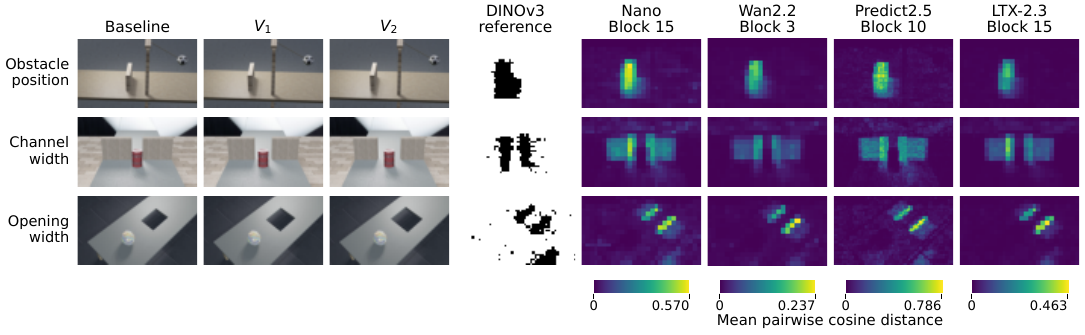}
  \caption{\textbf{Spatial responses to context exchange.}
  Columns 1--3 show frame~4 of each triplet. Column~4 shows the
  DINOv3 reference for frames~1--4. Heatmaps show the mean pairwise
  cosine distance at each backbone's supervised block for one noise
  draw per triplet. Each backbone has its own color scale.
  The second context slot spans frames~1--8 for LTX-2.3 and
  frames~1--4 for the other backbones.}
  \label{supp:fig:context-exchange-examples}
\end{figure}

We construct the DINOv3~\cite{simeoni2025dinov3}
visual change reference by thresholding the context
difference map $d_c$ defined in Sec.~\ref{sec:spatial_supervision} of the main
paper using $\tau_c$ in
Sec.~\ref{supp:geometry-supervision}, and mapping
the selected patches to the diagnostic token grid.
At the output of each block, we compute the three pairwise
cosine distance maps between features at the second
context slot and average the maps. We select the 45
largest values and compute their weighted mean using
the DINOv3 visual change reference as spatial weights.
We average first over the two noise draws within a group
and then equally across groups. Several middle blocks
show elevated regional responses. Block~15 ranks fourth,
with a mean regional response of 0.339.
Fig.~\ref{supp:fig:context-exchange-examples} shows
where these responses occur as obstacle position,
channel width, or opening width varies.

\subsection{Probes for Visual Changes}
\label{supp:probes}

We test whether differences between corresponding context features
predict the spatial pattern of the DINOv3 reference. We split
90 GeoReact-Train groups into disjoint sets of 54 for fitting,
18 for selection, and 18 for evaluation. Only the probe heads are
trained.

We extract features at the first native denoising step with seed~42.
At each context slot and spatial position, we normalize each group
member's $C$-channel feature vector to unit length. For each channel,
the probe input is $C$ times the mean of the three pairwise squared
differences in that channel. Each probe shares its weights across
spatial positions and both context slots.

For Cosmos-Nano, the linear probe maps 4,096 channels to one logit.
The MLP adds a hidden layer with 64 units and a ReLU activation.
We fit each probe for 800 updates using group-weighted
binary cross-entropy and AdamW~\cite{loshchilov2019decoupled} with weight decay $10^{-4}$.
The learning rate is
0.01 for linear probes and 0.001 for MLPs. Each batch contains six
scene groups and one control with zero feature differences.

\begin{figure}[!htbp]
  \centering
  \includegraphics[width=.95\textwidth]{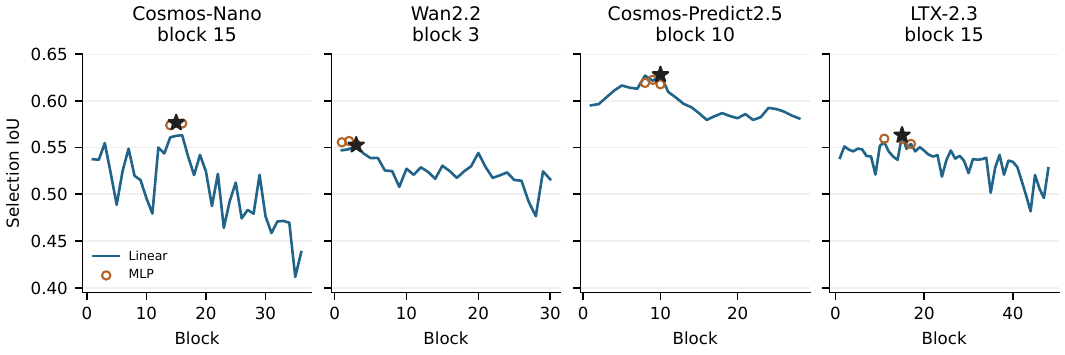}
  \caption{Weighted top-$k$ IoU on the 18 selection groups for
  each frozen backbone. Lines show linear probes, circles show
  MLP probes, and stars mark the selected heads.}
  \label{supp:fig:probes}
\end{figure}

Within a context slot, let $H_p$ indicate whether the probe logit at
position $p$ is among the top $k$, and let $W_p$ be the fractional
DINOv3 reference weight at that position. We compute
\[
  \mathrm{IoU}_{k}
  = \frac{\sum_p H_p W_p}
         {k + \sum_p W_p - \sum_p H_p W_p}.
\]
We average over slots with positive reference weight within each
group, then equally across groups. The budget $k$ is approximately
$10\%$ of the spatial tokens in each grid
(Table~\ref{supp:tab:probe-results}).
For each backbone, we fit a linear probe at every block and an MLP
at each of the three blocks with the highest linear selection scores.
We select the best MLP if its selection IoU exceeds that of the best
linear probe by at least 0.01. Otherwise, we select the best linear
probe. Fig.~\ref{supp:fig:probes} shows the selection scores.
Table~\ref{supp:tab:probe-results} reports the scores on the separate
evaluation groups.

\begin{table}[!htbp]
\centering
\small
\setlength{\tabcolsep}{3pt}
\caption{Feature probes for visual changes in four frozen backbones.
For each backbone, we select the probe and block on 18 groups
and report weighted top-$k$ IoU on 18 held-out groups.
Block indices start at one.}
\label{supp:tab:probe-results}
\begin{tabular*}{\textwidth}{@{\extracolsep{\fill}}lcccc@{}}
\toprule
 & Cosmos-Nano & Wan2.2 & Cosmos-Predict2.5 & LTX-2.3 \\
\midrule
Token grid (height $\times$ width)
 & $16\times28$ & $15\times26$ & $32\times56$ & $16\times28$ \\
Probe budget $k$
 & 45 & 39 & 179 & 45 \\
Selected probe (block)
 & MLP (15) & Linear (3) & Linear (10) & Linear (15) \\
Evaluation IoU (weighted top-$k$)
 & 0.5684 & 0.5469 & 0.6050 & 0.5541 \\
\bottomrule
\end{tabular*}
\end{table}

\subsection{Block Bypass}
\label{supp:bypass}

To assess how individual blocks influence generated motion,
we bypass one complete block at a time in frozen Cosmos-Nano.
An initial experiment
on six videos covers all 36 blocks. Based on the observed
changes in image quality, we exclude Blocks~1, 2, 4, 7, 27,
31, and~36 from further analysis. We evaluate the remaining
29 blocks on 20 source videos from eight configurations. For each candidate,
we replace the block with the identity mapping in both
guidance branches at all 40 denoising steps. The original
and bypassed generations share the source video, caption,
and sampling seed.

For each video, we average MUSIQ~\cite{ke2021musiq} over
all 49 frames and compute its absolute relative change
from the original generation. Over frames~8--48,
we measure the displacement of object centers tracked
in both generations as a percentage of the image diagonal.
We average over these observations within each video
and then equally across videos.
Among the 21 blocks with an absolute relative change
in mean MUSIQ of at most $10\%$ on every video,
Block~15 yields the largest mean displacement
($7.81\%$ of the image diagonal), as shown in
Fig.~\ref{fig:geometry-read-diagnostics}(c) of the main paper.

\paragraph{Analysis.}
Taken together, the diagnostics support using Block~15
for geometry-read supervision in Cosmos-Nano. It is among
the middle blocks that show elevated regional responses
to context exchange, and its features allow a probe to
localize visual changes. Bypassing this block also yields
the largest mean displacement among blocks satisfying
the MUSIQ criterion in Fig.~\ref{fig:geometry-read-diagnostics}(c) of the main paper.
For the other backbones, the feature probes select Block~3
for Wan2.2, Block~10 for Cosmos-Predict2.5, and Block~15
for LTX-2.3 (Table~\ref{supp:tab:probe-results}).
At the designated block in each backbone, we supervise
native attention from future object queries to context
tokens (Table~\ref{supp:tab:backbones}(a)).
Table~\ref{tab:ablation_read} of the main paper and Sec.~\ref{supp:sparse-read}
report the Cosmos-Nano ablations with LoRA in all 36
blocks and 12 selected blocks, respectively.

\begin{table}[!htbp]
\centering
\small
\setlength{\tabcolsep}{3pt}
\caption{Implementation settings for Geometry-Read training and
GeoReact-Bench inference. RGB bins indicate the frames associated
with each latent slot. Frame indices start at zero, and frame ranges
include both endpoints. Block indices start at one. Fine-tuning uses
2000 updates. For models with a cosine schedule, the schedule
horizon is 3,000 updates.}
\label{supp:tab:backbones}
\begin{tabular*}{\textwidth}{@{\extracolsep{\fill}}lcccc@{}}
\toprule
 & Cosmos-Nano & Wan2.2 & Cosmos-Predict2.5 & LTX-2.3 \\
\midrule
\multicolumn{5}{@{}l}{\textbf{(a) Geometry-Read supervision}} \\
Supervised block
 & 15 & 3 & 10 & 15 \\
Context RGB bins
 & $\{0\},\{1,\ldots,4\}$ & $\{0\},\{1,\ldots,4\}$
 & $\{0\},\{1,\ldots,4\}$ & $\{0\},\{1,\ldots,8\}$ \\
Future RGB bins
 & 5--8, $\ldots$, 45--48 & 5--8, $\ldots$, 45--48
 & 5--8, $\ldots$, 45--48 & 9--16, $\ldots$, 41--48 \\
Min.\ valid future bins
 & 4 of 11 & 4 of 11 & 4 of 11 (coarse) & 2 of 5 \\
Groups eligible for $\mathcal L_{\rm read}$
 & 488 & 488 & 488 & 345 \\
\midrule
\multicolumn{5}{@{}l}{\textbf{(b) LoRA fine-tuning}} \\
Number of LoRA blocks
 & 36 & 30 & 28 & 48 \\
Peak learning rate
 & $10^{-4}$ & $10^{-5}$ & $10^{-4}$ & $10^{-4}$ \\
AdamW $(\beta_1,\beta_2)$
 & $(0.9,0.95)$ & $(0.9,0.999)$ & $(0.9,0.95)$ & $(0.9,0.999)$ \\
AdamW $\epsilon$
 & $10^{-6}$ & $10^{-8}$ & $10^{-6}$ & $10^{-8}$ \\
Weight decay
 & 0 & $10^{-4}$ & 0 & 0.01 \\
Warmup steps
 & 100 & 100 & 100 & 100 \\
Warmup initial factor
 & 0 & -- & 0.01 & 0 \\
Schedule after warmup
 & Cosine & Constant & Cosine & Cosine \\
Gradient-norm clip
 & 0.1 & 1.0 & 0.1 & 1.0 \\
\midrule
\multicolumn{5}{@{}l}{\textbf{(c) GeoReact-Bench inference}} \\
Output ($W\times H$)
 & $896\times512$ & $832\times480$ & $896\times512$ & $896\times512$ \\
Input frames (RGB)
 & 0--4 & 0--4 & 0--4 & 0--8 \\
Evaluated future frames (RGB)
 & 5--48 & 5--48 & 5--48 & 9--48 \\
Denoising steps
 & 40 & 40 & 35 & 30 \\
Native guidance
 & 6 & 1 (CFG off) & 7 & Video CFG 3 \\
Sampler settings
 & UniPC (shift 10) & UniPC (shift 5) & FlowUniPC & LTX2Scheduler / Euler \\
\bottomrule
\end{tabular*}
\end{table}

\section{Geometry-Read Supervision}
\label{supp:geometry-supervision}

\paragraph{Geometry target and background reference.}
Geometry-Read uses the same DINOv3 context difference
map $d_c$ (main paper, Sec.~\ref{sec:spatial_supervision}).
For context slot $c$, we set
$\tau_c=\max\{P_{90}(d_c),10^{-5}\}$,
where $P_{90}$ denotes the spatial 90th percentile.
We area-average $\mathbf{1}[d_c>\tau_c]$ onto the
spatial grid used for supervision, accounting for
Wan2.2's resize and crop. We then set the weights of
cells covered by conservative moving-object projections
from any triplet member to zero to obtain
$\mathcal M_{\rm tgt}$.
For $\mathcal M_{\rm bg}$, we sample zero-target cells
outside these projections using a group-specific seed.
Selected cells receive unit weight, with a fractional
final weight if needed to match the total target weight
in each slot. Both maps are shared within each group.

\paragraph{Future object queries and Read loss.}
For each moving object in $X_i$, a future RGB bin is
valid if its projected center from the simulated
trajectory lies within its visible instance mask in
every frame of the bin. For each valid bin, we map the
mean projected center to the corresponding token and
include its index in $Q_i$.
Trajectory evaluation uses the visible instance-mask
centroid (Appendix~\ref{supp:metrics}). For Cosmos-Predict2.5, region weights and query
locations on the coarse grid are expanded to the
corresponding $2\times2$ token regions.
For Geometry-Read supervision, triplet members must
have matched context motion and each must satisfy the
minimum number of valid future bins in
Table~\ref{supp:tab:backbones}(a).
Each
context slot needs at least one unit of target weight and enough
eligible background cells to match it.
The native softmax includes text and video keys in Cosmos-Nano
and video self-attention keys in the other three backbones.
We set $m=0.01$ and $\lambda=0.1$. Videos outside
$\mathcal I_{\rm read}$ contribute zero to $\mathcal L_{\rm read}$,
which is averaged over all $N$ videos in the batch.

\section{Inference and Baselines}
\label{supp:inference}

\paragraph{Checkpoints.}
For Cosmos-Nano~\cite{nvidia2026cosmos3}, we use
\nolinkurl{nvidia/Cosmos3-Nano}. For Cosmos-Predict2.5~\cite{nvidia2025worldsimulationvideofoundation}, we use
the base post-trained BF16 EMA checkpoint from
\nolinkurl{nvidia/Cosmos-Predict2.5-2B}. For
LTX-2.3~\cite{hacohen2026ltx2}, we use
\nolinkurl{ltx-2.3-22b-dev.safetensors} from
\nolinkurl{Lightricks/LTX-2.3}.

All Wan2.2 methods use components from
\nolinkurl{Wan-AI/Wan2.2-TI2V-5B-Diffusers}~\cite{wan2025} with the Stage-1
V2V DiT from \nolinkurl{HappyP4nda/PhysRVG}~\cite{zhang2026physrvg}. V2V Base and
WMReward use the Stage-1 weights directly. PhysRVG adds its
released Stage-2 LoRA, and +GeoReact adds the adapters trained
on GeoReact-Train.

\paragraph{Sampling.}
Each GeoReact-Bench output contains 49 frames at 24\,fps,
including the observed context. Within each backbone, all methods
use the same context window, scored future frames, and sampler
(Table~\ref{supp:tab:backbones}(c)). We use seed~42 for
single-sample runs. For Cosmos-Predict2.5, the native guidance
setting of~7 corresponds to a classifier-free guidance scale of~8.
For LTX-2.3, we use spatiotemporal guidance at block~28 with
scale~1, a rescaling factor of~0.7, and a modality guidance
scale of~3.

\paragraph{Text conditioning.}
Cosmos-Nano uses its training caption format with the metadata
suffix and negative conditioning for visual quality.
Cosmos-Predict2.5 uses its official negative conditioning.
LTX-2.3 uses an empty negative prompt with prompt enhancement
disabled. 
For Wan2.2, the V2V Base, WMReward, and +GeoReact variants use
scene captions describing the initial conditions. PhysRVG uses
its released prompt, ``The video shows rigid body motion.''

\paragraph{WMReward.}
For the WMReward BoN4 baseline on Cosmos-Nano and
Wan2.2, we generate four candidates per input with
seeds 42--45 and score them using the WMReward~\cite{yuan2026wmreward}
V-JEPA~2 ViT-g encoder~\cite{assran2025vjepa2} with the official \nolinkurl{vitg.pt}
weights. We score five 16-frame windows starting at frame~0
with a stride of eight frames and eight context frames per
window. Candidate ranking thus covers frames 0--47. We select
the candidate with the lowest surprise score, breaking ties
in generation order, and evaluate it using the metric-specific
frame windows in Appendix~\ref{supp:metrics}.

\section{GeoReact-Bench Results}

\subsection{Pairwise Results}

\begin{table}[!htbp]
\centering\small
\caption{Number of pairs with lower error under GeoReact
($\Delta<0$) and mean change in error for each pair type.}
\label{supp:tab:pairdiff}
\begin{tabular}{@{}lrrrr@{}}
\toprule
&\multicolumn{2}{c}{Response (57)}
&\multicolumn{2}{c}{Preservation (38)}\\
Backbone & $\Delta<0$ & Mean $\Delta$
& $\Delta<0$ & Mean $\Delta$\\
\midrule
Cosmos-Nano & 33 & $-6.051$ & 18 & $-2.740$\\
Wan2.2      & 28 & $-1.869$ & 25 & $+1.695$\\
Predict2.5  & 40 & $-3.159$ & 23 & $-2.759$\\
LTX-2.3     & 49 & $-6.425$ & 27 & $-2.430$\\
\bottomrule
\end{tabular}
\end{table}

For each registered pair, we compute the change in pair
cost $\Delta$ by subtracting the cost of the pretrained
baseline (V2V Base for Wan2.2) from that of +GeoReact.
We use the same $\times100$ scale as $R_{\mathrm{abs}}$
and $D_{\mathrm{geo}}$ (Appendix~\ref{supp:metrics}).

Table~\ref{supp:tab:pairdiff} shows that +GeoReact reduces
$R_{\mathrm{abs}}$ across all four backbones, with lower
pairwise errors on 28--49 of the 57 motion-changing pairs.
For motion-preserving pairs, three backbones achieve lower
$D_{\mathrm{geo}}$. Wan2.2 reduces the error on 25 of 38
pairs, but the increases in error outweigh these reductions,
consistent with the tradeoff reported in Sec.~\ref{sec:main-results} of the
main paper.

\subsection{12-Block LoRA Ablation}
\label{supp:sparse-read}

\begin{figure}[!htbp]
\centering
\includegraphics[width=\textwidth]{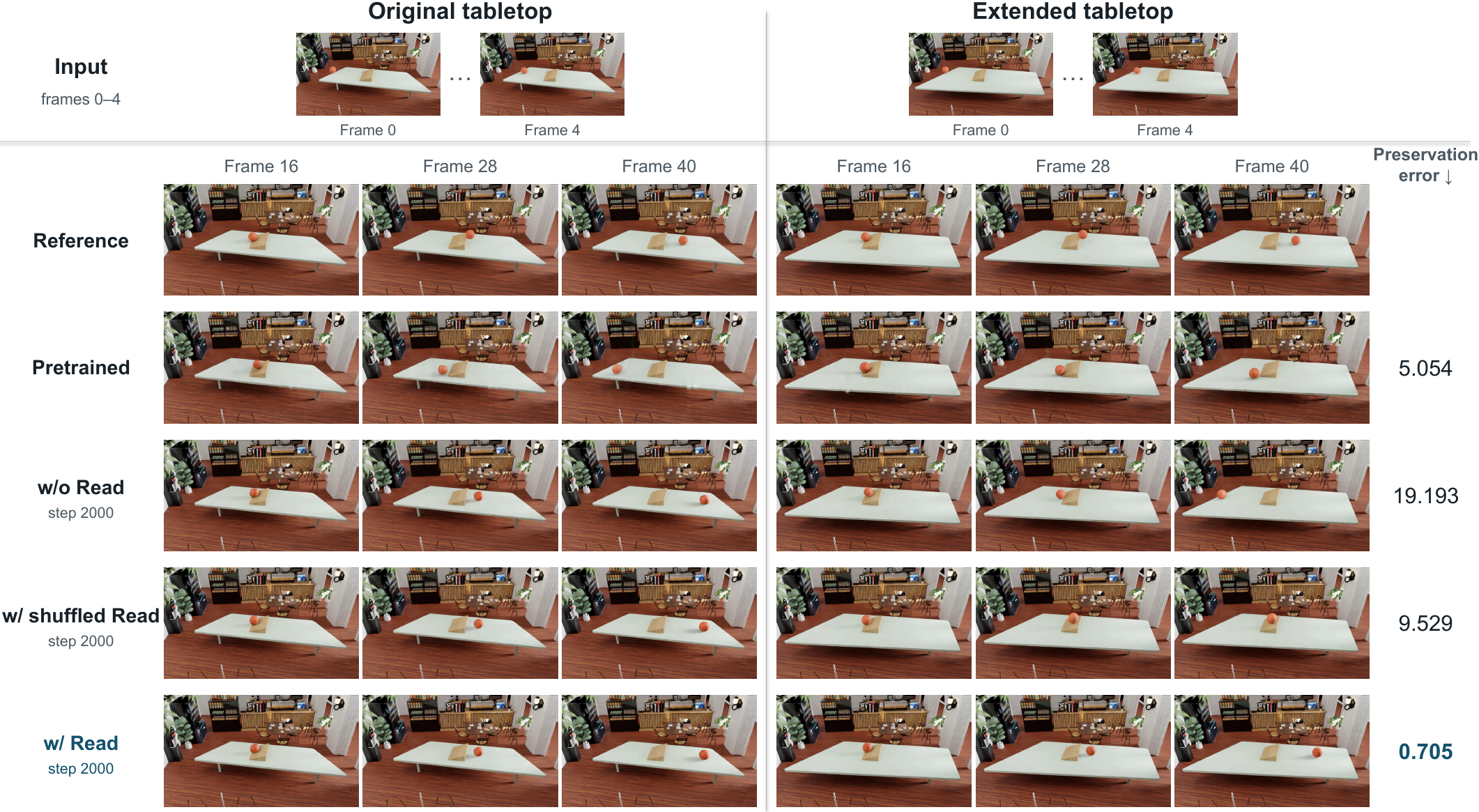}
\caption{\textbf{Qualitative geometry-read ablations on Cosmos-Nano with 12-block LoRA.}}
\label{supp:fig:sparse-ramp}
\end{figure}

We further evaluate Geometry-Read with rank-32 LoRA
in 12 of the 36 Cosmos-Nano blocks.  Among the 29
candidates in Sec.~\ref{supp:bypass}, we select those
satisfying two criteria on each of 12 videos from four groups: an absolute
relative change in mean MUSIQ of at most $10\%$ and
successful target tracking in both generations on at
least $90\%$ of frames 8--48.
The selected blocks are 6, 11, 15, 17, 22, 24, 26,
28, 29, 32, 33, and 34.

We first train the LoRA adapters in the 12 selected blocks for
1000 ordinary FM updates. From this checkpoint, we continue
training for 1000 grouped FM updates under three settings, using
identical batches, noise samples, and optimization settings.
We compare grouped FM alone with two Geometry-Read
settings using either the geometry targets defined in
Sec.~\ref{sec:spatial_supervision} of the main paper or their spatially shuffled
counterparts.
In both Geometry-Read
settings, we apply the loss at Block~15 with weight $\lambda=0.1$.
To construct the shuffled target, we randomly reassign the nonzero
target weights to context cells outside the original target region,
moving object regions, and the background reference. 
This preserves the target weight values, background
reference, and future object queries.
We use the
same mapping for all three videos and both context slots within
each group.

\begin{table}[!htbp]
\centering\scriptsize
\setlength{\tabcolsep}{2pt}
\caption{\textbf{Geometry-Read ablations on Cosmos-Nano with 12-block LoRA.}}
\label{supp:tab:sparse}
\begin{tabular*}{\columnwidth}{@{\extracolsep{\fill}}lrrrrrr@{}}
\toprule
\textbf{Method} & \textbf{Step} & $E\downarrow$ & $R_{\mathrm{abs}}\downarrow$
& $D_{\mathrm{geo}}\downarrow$
& \shortstack{TLC\\(\%)$\downarrow$}
& \shortstack{PPC\\(\%)$\uparrow$}\\
\midrule
Pretrained & -- & 10.322 & 11.893 & 6.116 & 8.684 & 63.16\\
\midrule
\multicolumn{7}{@{}l}{12-block LoRA (ordinary FM initialization)}\\
w/o Read         & 2000 & 6.612 & 6.436 & 4.207 & 2.439 & \textbf{82.11}\\
w/ shuffled Read & 2000 & 6.307 & 5.560 & 4.948 & 3.640 & 81.05\\
w/ Read          & 2000 & \textbf{6.057} & \textbf{5.496} & \textbf{3.956} & \textbf{1.755} & \textbf{82.11}\\
\bottomrule
\end{tabular*}
\end{table}

\paragraph{Results.}
Consistent with Table~\ref{tab:ablation_read} of the main paper, Geometry-Read
reduces $R_{\mathrm{abs}}$ under 12-block LoRA
(Table~\ref{supp:tab:sparse}).
Relative to grouped FM alone, the geometry targets and
shuffled targets reduce $R_{\mathrm{abs}}$ by 14.6\%
and 13.6\%, respectively, but differ in motion
preservation and target integrity.
The geometry targets reduce $D_{\mathrm{geo}}$ from
4.207 to 3.956 and TLC from 2.439\% to 1.755\%,
whereas shuffled targets increase both metrics.
With the geometry targets, response error decreases
on 26 of the 57 motion-changing pairs, while PPC
remains unchanged at 82.11\%.

Fig.~\ref{supp:fig:sparse-ramp} shows a motion-preserving pair
in which the basketball clears the ramp at both tabletop lengths
in the simulation. The pretrained model predicts rollback in
both scenes. All three fine-tuned models predict a crossing
on the original tabletop. On the extended tabletop, the ball
rolls back without Read, stops on the ramp with shuffled targets,
and clears the ramp with the geometry targets (w/ Read). 
The geometry targets yield the lowest pairwise
preservation error (0.705).

\section{CRONOS and Physics-IQ Verified}

\subsection{CRONOS}
For each of the 675 cases in CRONOS~\cite{begiristain2026cronos}, we use five
context frames and predict 44 frames at $896\times512$ and
24\,fps with 40 UniPC steps, guidance 6 and shift 10. The
reference has 90 frames at 30\,fps. Scoring uses the time interval
shared by the prediction and reference. For CRONOS, we evaluate Success Rate and Physical Plausibility with Qwen3.8-Omni-Flash in place of Qwen3-VL-32B-Instruct.

\begin{table}[!htbp]
\centering
\caption{\textbf{CRONOS results on paired cases.}}
\label{supp:tab:cronos}
\begin{tabular}{@{}lrr@{}}
\toprule
Metric & Pretrained & +GeoReact\\
\midrule
Success rate ($\%$)\,$\uparrow$ & 16.89 & \textbf{27.56} \\
Successful cases\,$\uparrow$ & 114 & \textbf{186} \\
Background MSE\,$\downarrow$ & 0.004746 & \textbf{0.002167} \\
Motion similarity\,$\uparrow$ & 0.6252 & \textbf{0.6845} \\
Appearance stability\,$\uparrow$ & 0.5154 & \textbf{0.5522} \\
Shape Chamfer distance\,$\downarrow$ & 0.011398 & \textbf{0.007870} \\
Physical plausibility\,$\uparrow$ & 0.9380 & \textbf{0.9424} \\
Object disappearance\,$\downarrow$ & 0.04444 & \textbf{0.00889} \\
\bottomrule
\end{tabular}
\end{table}

\begin{figure}[!htbp]
\centering
\includegraphics[width=.88\textwidth]{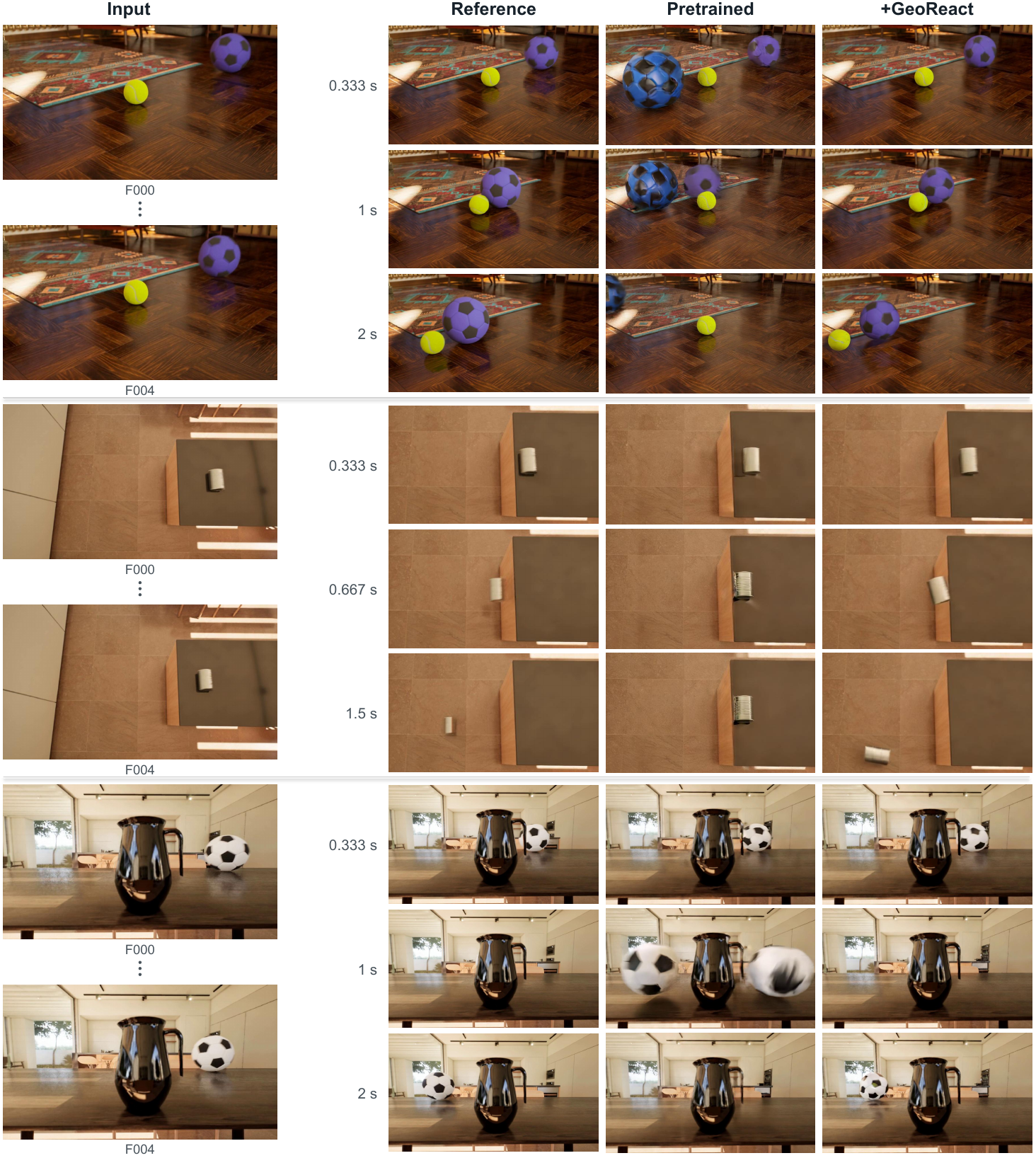}
\caption{\textbf{Qualitative results on CRONOS benchmark.}
Context shows frames~0 and~4.}
\label{supp:fig:cronos-motion}
\end{figure}

Compared with the pretrained model, +GeoReact raises the success
rate from 16.89\% to 27.56\% (Table~\ref{supp:tab:cronos}),
with 101 cases changing from failure to success and 29 from
success to failure.
In the top example of Fig.~\ref{supp:fig:cronos-motion}, the soccer
ball knocks the tennis ball to the left in both the reference and
the GeoReact prediction. The tennis ball travels farther with
GeoReact. The pretrained model introduces a third ball while the
tennis ball remains near its initial position. In the middle example,
the can falls from the counter in the reference and with GeoReact,
but stays on the counter in the pretrained prediction. In the bottom
example, a single ball emerges to the left of the jar in the
reference and with GeoReact. The pretrained prediction shows two
balls at 1\,s and none at 2\,s.

\subsection{Physics-IQ Verified}

\begin{figure}[!htbp]
\centering
\includegraphics[width=.88\textwidth]{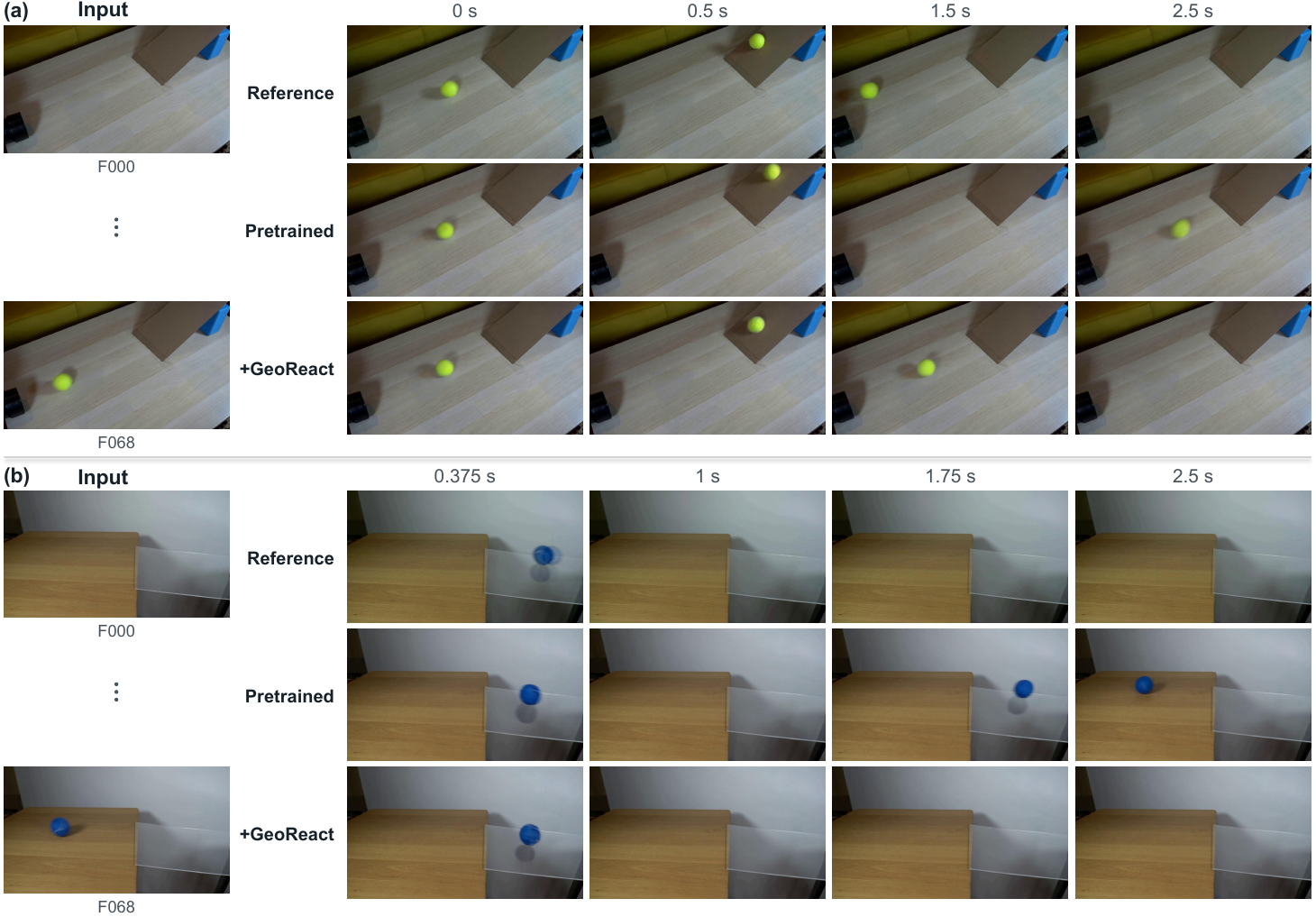}
\caption{\textbf{Qualitative results on Physics-IQ Verified.}
The input column shows source frames~0 and~68.}
\label{supp:fig:physicsiq-motion}
\end{figure}

\begin{table}[!htbp]
\centering
\small
\caption{\textbf{Physics-IQ Verified results over 198 views.}
The Verified score is 100 times the mean per-view final score.
Component scores use the official 0--1 normalization.
Higher values indicate better performance for all metrics.}
\label{supp:tab:physics}
\begin{tabular*}{\columnwidth}{@{\extracolsep{\fill}}lrr@{}}
\toprule
Metric & Pretrained & +GeoReact \\
\midrule
Verified score\,$\uparrow$ & 51.85 & \textbf{56.26} \\
Spatiotemporal score\,$\uparrow$ & 0.484496 & \textbf{0.554768} \\
Spatial score\,$\uparrow$ & 0.645745 & \textbf{0.668539} \\
Weighted spatial score\,$\uparrow$ & 0.549175 & \textbf{0.575217} \\
MSE score\,$\uparrow$ & 0.394740 & \textbf{0.451924} \\
\bottomrule
\end{tabular*}
\end{table}

We evaluate pretrained Cosmos-Nano and +GeoReact on 66 scenes
with three views per scene, generating one continuation per view
for each model~\cite{motamed2026physicsiq,radsch2026physicsiqverified}.
Following the protocol in Sec.~\ref{sec:cross_benchmark} of the main paper,
we use three-second prefixes and retain the final
120 frames of each 189-frame output for evaluation.
We generate at $1280\times720$ using 50 UniPC~\cite{zhao2023unipc} steps, guidance 3,
and shift 4.75.
In Fig.~\ref{supp:fig:physicsiq-motion}, GeoReact follows the
reference motion as the ball returns from the ramp in (a) and
leaves the tabletop in (b). 
The pretrained model predicts a delayed return in (a) and
an incorrect reappearance of the ball on the tabletop at 2.5\,s
in (b).

\clearpage
\section{Prompt Templates}
\label{supp:prompt}
\subsection{Geometry Proposal Prompt}
\noindent\begin{minipage}{\textwidth}
\centering
\includegraphics[width=.98\textwidth]
{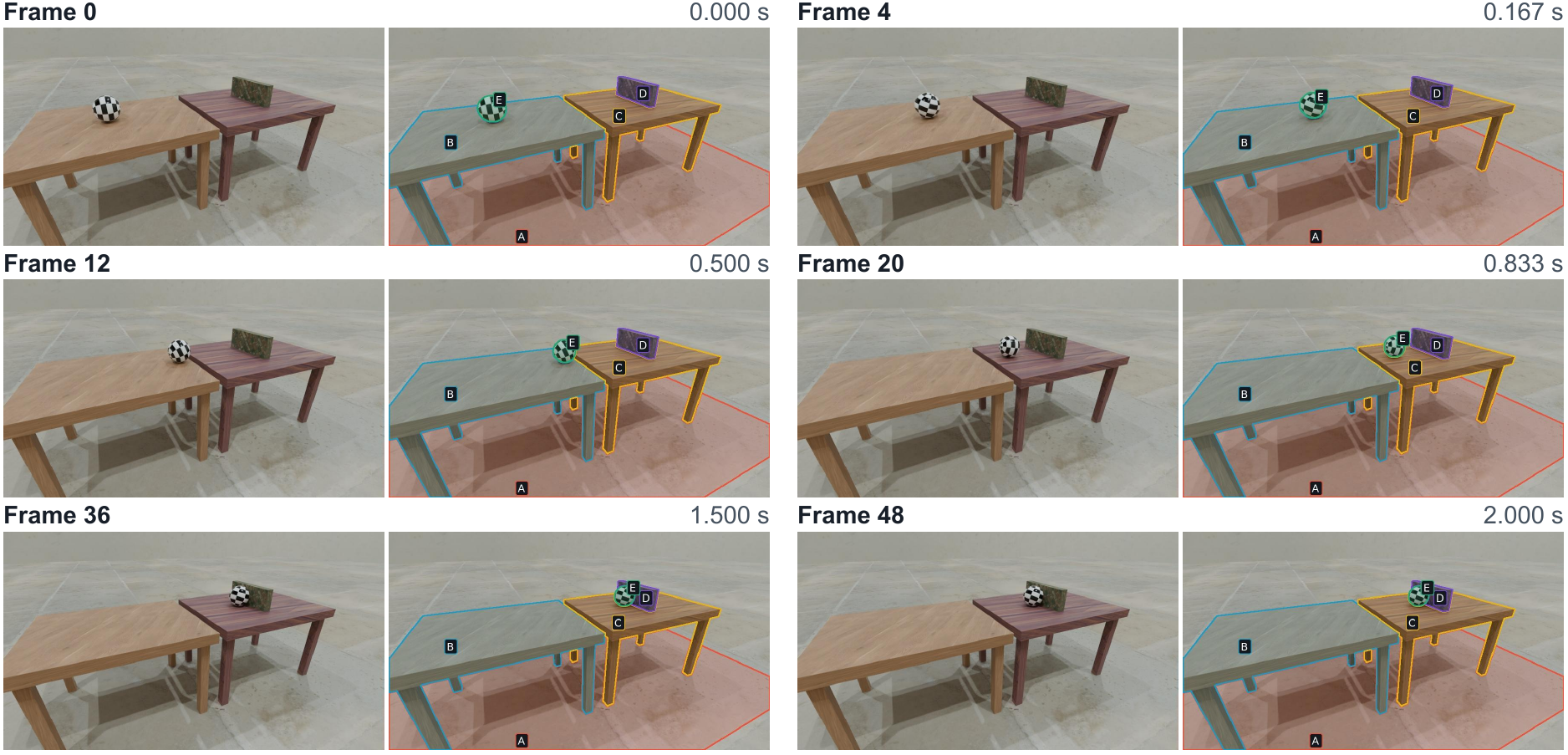}
\captionof{figure}{
\textbf{RGB frames input to the geometry-proposal model.}
Six baseline RGB frames from a two-table gap scene are shown
alongside their object-ID annotations.
}
\label{supp:fig:geometry-proposal-input}
\end{minipage}\par

\begin{promptbox}{Geometry Proposal Prompt}
You propose geometry-intervention intervals for one physics-video baseline. Inputs are
timestamped unaltered/annotated baseline frames and an exact simulator object/parameter
catalog. The goal is useful, visible geometric variation under fixed initial conditions.
Your intervals are hypotheses for randomized simulation, not certified feasible ranges
or final effective/irrelevant labels.

\noindent\textbf{1. Bind to real objects and edit semantics.}\par\nopagebreak[4]
Use the catalog name and visible mask letter. Legacy object\_id/member\_ids are opaque
identifiers, not object names. Read the original frames for shape; use overlays only for
identification. The catalog defines units, full dimensions, world/local axes, anchors
and coupled collision pieces. Treat its numeric current geometry and initial state as
authoritative when perspective is ambiguous. Distinguish sloping side walls from
top-surface slope. Preserve every moving body's shape, mass, material, initial
position/orientation and linear/angular velocity. Preserve object identities/counts,
fixed supports, constraints, room, camera, lighting and timebase. Change one declared
property of one stationary semantic entity per simulated variant.

\noindent\textbf{2. Choose useful variables instead of enumerating the interface.}\par\nopagebreak[4]
Return at most six distinct executable target/property pairs, ordered by priority for
THIS baseline. Fewer are appropriate when only a few independent changes are useful.
Prefer changes that can alter whether, where, when or in which direction an interaction
occurs. A visible trajectory-preserving control is also useful, but should not dominate
the proposal. Do not list a property solely because it exists in the catalog. Do not
duplicate a gap or relative-height relation under another name; bind one endpoint
property. Prefer top\_height\_m when it is the intended interface rather than listing an
equivalent body height. Describe a plausible but unsupported geometric variable
separately; never invent an executable field.

\noindent\textbf{3. Propose one or two continuous intervals for each selected property.}\par\nopagebreak[4]
All endpoints MUST be absolute replacement values in the exact unit of the catalog
property, never offsets, percentages, scale factors, lists of fixed test values or
sampling counts. Echo the exact baseline\_value and unit. Each lower must be strictly
below upper. Intervals for one property must not overlap; touching endpoints are
allowed. Sizes must remain positive and above the supplied minimum solid extent. Yaw is
an absolute angle in degrees; do not use an interval spanning a full 360-degree turn.
The program, not you, chooses random samples inside these intervals.

Derive endpoints from the actual geometry: moving-object dimensions, its observed swept
path, obstacle coverage, passage/aperture margins, support edges, relative heights,
orientation and available space. Explain the connection between these facts and the
proposed bounds. Do not mechanically reuse one set of multipliers, translations or
angles across baselines. The same numeric range can be appropriate in two scenes, but
must be justified by their geometry rather than forced to differ. If useful, give
separate intervals on different sides of an estimated interaction boundary, or an
additional interval expected to preserve motion while changing visible geometry.
Boundary estimates are uncertain and must be stated as such. A broad interval is
acceptable when its uncertainty is explained; avoid making every range extremely narrow
around one guessed value.

Sampling separation contract (enforced by the program, not extra JSON fields): for each
target/property, let L be the sum of the lengths of its disjoint intervals, excluding
gaps between intervals. The minimum separation is 0.20 * L; for degree-valued angles use
max(0.20 * L, 15 degrees). Every new sample must respect this separation from the
baseline, all previously sampled values for this group/property, and every other new
value. Prior larger spacing is retained across rounds, so narrower later ranges cannot
bypass it. Absolute yaw uses shortest distance modulo 360 degrees. Do not evade the
constraint by splitting, narrowing or shifting periodic copies of a range. Propose
well-supported intervals that can contain clearly separated alternatives. When space is
limited, fewer than six samples, including zero, are acceptable; never enlarge
physically unjustified ranges merely to fill a quota. Parameter separation does not
certify visible first-frame differences: geometric visibility and image-based duplicate
screening still apply.

\noindent\textbf{4. Preserve the fixed setup and be explicit about uncertainty.}\par\nopagebreak[4]
Avoid bounds that obviously remove initial support, create initial interpenetration,
disconnect a supported static object, or require a second independent edit. Do not
repair initial poses or silently move support furniture. Account for the catalog's
anchored-face/rotation conventions and composite entities. If the current evidence
cannot support a useful executable interval, omit that property and explain the
limitation in selection\_rationale. Ranges may include motion-preserving and
motion-changing samples; do not promise all values are effective or valid. All
candidates still undergo independent physical, stability, visibility and duplicate
screening. Do not use prior variant outcomes unless supplied as explicit feedback.

For each interval, set intent to interaction\_change, visible\_control or mixed as a
hypothesis only. Give concise frame-grounded evidence, conditional motion reasoning, and
support/geometry constraints. Include the geometric reason for both interval endpoints.
Do not invent contacts from sparse frames.

Return only JSON matching the supplied schema. Format-only skeleton below: replace every
placeholder, and use actual JSON numbers for baseline\_value/lower/upper. The skeleton
deliberately provides no numerical example to avoid copying its ranges.
\lstset{basicstyle=\ttfamily\fontsize{8}{9}\selectfont,columns=fullflexible,
    keepspaces=true,showstringspaces=false,breaklines=true,
    breakatwhitespace=false,breakautoindent=false,breakindent=0pt,
    aboveskip=2pt,belowskip=2pt,numbers=none}
\begin{lstlisting}
{"selection_rationale":"<why these properties and ranges suit this baseline>",
  "geometry_variables":[{"object_or_relation":"<letter and catalog name>","geometry_variable":"<one independent property>",
  "simulation_edit":{"target_id":"<exact catalog letter>","property_id":"<exact executable property>","mapping_status":"mapped"},
  "baseline_value":"<catalog number>","unit":"<m or deg>",
  "intervals":[{"lower":"<absolute numeric lower bound>","upper":"<absolute numeric upper bound>","intent":"interaction_change",
  "bounds_rationale":"<how actual dimensions/clearances/path justify both bounds; include uncertainty>"}],
  "visual_evidence":"<frames and visible facts>",
  "motion_hypothesis":"<conditional motion response, not a guaranteed result>",
  "conditions_and_control_caveats":"<fixed-support, initial-state and no-effect caveats>"}],
  "unsupported_variables":[{"target_id":"<catalog letter>","geometry_variable":"<unsupported geometric property>","reason":"<why useful and what edit interface is missing>"}]}
\end{lstlisting}

\medskip
\noindent\textbf{Example input.}\par\nopagebreak[4]
\begin{lstlisting}
{"case_id": "...", "frame_indices": [0, 4, 12, 20, 36, 48], "fps": 24, "duration_s": 2.0,
 "object_catalog": {"group_id": "...", "mechanism": "...",
   "coordinate_system": "Right-handed XYZ; world Z up; full extents in meters and angles in degrees; explicit local basis per object",
   "objects": [...], "protected_environment": "All room meshes, support floor, lights and camera fixed",
   "parameters_scope": "Capability registry, not causal labels; dynamic state and support are rechecked after each edit.",
   "source_definition_sha256": "..."},
 "generation_version": "geometry-interval-proposal-v2",
 "note": "Only this baseline and its current physical geometry/initial state are supplied; no variant truth/outcomes or sampling values."}
\end{lstlisting}
\begin{lstlisting}
Executable target_id values are mask LETTERS, never object_id. Exact binding table: {...}
\end{lstlisting}
\begin{lstlisting}
Actual downstream screening contract, not variant ground truth:
{
  "version": "proposal-screening-context-v1", "rules_version": "geometry-auto-rules-v1.3.3-production19-training",
  "goal": {"minimum_effective_fraction": 0.7, "maximum_proposal_rounds": 2},
  "first_frame_screening": {...}, "geometry_constraints": {...}, "camera": {...}, "image_size": [896, 512],
  "explanation": "Intervals should support several visibly different geometry alternatives. The same visibility gate compares each candidate to the baseline AND other retained candidates. Tiny changes around an interaction threshold may change physics but still fail visibility. Consider independent useful properties and justified intervals on both sides of interaction transitions. Do not expand unjustified bounds or promise effective labels to satisfy a quota. Dynamic bodies, initial states and camera remain fixed; the simulator and unchanged gates decide acceptance."
}
\end{lstlisting}
\end{promptbox}
\begingroup
\captionof{figure}{Instructions, output schema, and example input for proposing geometric variations of a baseline scene.}
\label{supp:fig:geometry-proposal-prompt}
\endgroup

\subsection{PPC Evaluation Prompt}
\label{supp:ppc-prompt-section}

\begin{promptbox}{PPC Evaluation Prompt}
\textbf{System message.} Evaluate the supplied images and stated conditions. Return only the requested JSON. Do not use a reference outcome or assume either video is correct.
\par\textbf{User message.}
The image has two time-ordered rows, Video1 and Video2. Each column is a different time, not a separate simultaneous object. SRC000 and SRC004 are the first and last frames of the effective source context (SRC000--SRC004); SRC008, SRC016, SRC024, SRC032, SRC040 and SRC048 are generated future samples at 24 fps. The intermediate context frames are not shown. All task objects and structures are rigid but may move or rotate.

Task entities: The context ball and the two upright gate blocks.
Comparison target: The context ball's passage behavior during its first approach to the opening.
Verified shared conditions:
- The two source worlds use the same camera and base scene.
- Their recorded source motion states agree over source frames
  SRC000--SRC004.
Other verified properties: not specified

\textbf{SCENE OBSERVATION}\par\nopagebreak
Compare passage or blockage during the first approach, rather than how much of the target is visible. Locate the inner edges from the context and track the target before, within and beyond the opening. If the passage/blockage relationship cannot be read, identify what remains unknown; a visibility difference alone does not establish that relationship.

\textbf{JUDGMENT}\par\nopagebreak
First identify the geometry change from the context and describe the same target's actual motion in each video. Check target correspondence through the relevant interaction, including simultaneous extra entities. Do not explain an outcome by substituting another object or a future structural artifact for the original target or geometry.

Judge only the specified response relationship, not overall video quality. A separate defect matters here only if it prevents this comparison. Use later samples to resolve temporary overlaps; an ambiguous single frame alone does not destroy an otherwise recoverable identity. Missing exact contact or hidden parameter values does not prevent a qualitative judgment unless that information is essential. Rotation, perspective and occlusion are not themselves physical violations. Do not invent unseen forces, different initial speeds or material differences.

PASS: The target response is readable and its relationship is supported by the specific visible geometry and stated conditions. Different geometry may preserve motion. A merely possible contact or absence of contradiction is insufficient.
FAIL: An established cross-video response contradicts a physical constraint under the supplied conditions. State the constraint.
UNCERTAIN: A specific unresolved observation, essential condition or disrupted target/geometry correspondence prevents this comparison. Do not use uncertainty about exact timing to dismiss otherwise readable motion.

\textbf{OUTPUT}\par\nopagebreak
Return exactly six fields: geometry\_change, video1, video2, verdict, evidence, reason.
geometry\_change, video1 and video2 are brief factual descriptions. verdict is PASS, FAIL or UNCERTAIN. evidence is an array of supplied frame IDs with row prefixes, such as Video1:SRC016. reason is one or two short sentences connecting the observed relationship to the geometry or stating the specific limitation. Do not invent frames or exact contact times.

\end{promptbox}
\begingroup
\captionof{figure}{System and user messages for evaluating a gate-passage example under the five-context-frame protocol.}
\label{supp:fig:ppc-prompt}
\endgroup